\documentclass[12pt]{article}

\usepackage[margin=1in]{geometry}
\usepackage{amsmath,amssymb,graphicx,hyperref}
\usepackage{booktabs}
\usepackage{tabularx}
\usepackage{array}
\usepackage[table]{xcolor}
\usepackage[numbers]{natbib}
\usepackage{authblk}
\usepackage{wrapfig}

\hypersetup{
  colorlinks=true,
  linkcolor=blue!60!black,
  citecolor=blue!60!black,
  urlcolor=blue!60!black
}

\definecolor{posgreen}{RGB}{0,120,70}
\definecolor{negred}{RGB}{190,45,45}

\definecolor{sectiongray}{RGB}{242,242,242}
\newcolumntype{Y}{>{\raggedright\arraybackslash}X}

\newcommand{\algname}[1]{\texttt{#1}}

\newcommand{\pdm}{\algname{P-DM}}
\newcommand{\cdm}{\algname{C-DM}}
\newcommand{\prfm}{\algname{P-RFM}}
\newcommand{\crfm}{\algname{C-RFM}}
\newcommand{\ctxprfm}{\algname{Ctx-P-RFM}}
\newcommand{\ctxcrfm}{\algname{Ctx-C-RFM}}
\newcommand{\jointcs}{\algname{Joint-CS}}
\newcommand{\bowrfm}{\algname{BoW-RFM}}
\newcommand{\seqrfm}{\algname{Seq-RFM}}

\newcommand{\avg}{\operatorname{Avg}}

\title{\large\textbf{\textbf{Beyond Prompt Activations: Steering Language Models\\with Completion Trajectories}}}

\author[1]{Zimeng Wang}
\author[1]{Christos Thrampoulidis}
\affil[1]{University of British Columbia}

\date{}

\begin{document}

\maketitle
{\renewcommand\thefootnote{}\footnotetext{Code available at \url{https://github.com/Mabelwang233/Completion_Supervised_Steering}.}}
\begin{abstract}
Supervised activation steering controls a language model post hoc by adding to its hidden states a concept direction learned from labeled training data. While standard methods learn from input prompts labeled by whether they invoke the concept, we study learning directions from matched concept-expressing and neutral model completions, which expose how the target behavior is expressed during generation. We find that learning concept directions from completions consistently outperforms prompt supervision across both linear difference-in-means and nonlinear Recursive Feature Machines (RFMs). Building on this, we introduce Completion RFM, which applies RFMs to completion trajectories, and two variants for context-dependent control that learn a steering controller either on top of a frozen Completion RFM direction or jointly with it. We present our methods and the baselines in a unified way and evaluate them on Llama-3.1-8B-Instruct, Llama-3.3-70B-Instruct (4-bit), and Qwen2.5-7B-Instruct across 90 persona, fear, and expert concepts, confirming higher judge scores for completion supervision in most settings.
\end{abstract}


\section{Introduction}
\label{sec:intro}

Through pretraining and post-training, large language models (LLMs) encode a broad range of concepts in their parameters, including style, sentiment, and persona traits ~\cite{radford2017learning,templeton2024scaling,
sofroniew2026emotion,chen2025persona}. How and where such concepts are represented is an active research question motivated in part by the goal of being able to monitor concepts and to guide training toward desired behaviors.

A simpler alternative to modifying training is  changing post hoc the model's activations while leaving its weights untouched \cite{turner2023activation,rimsky2024steering}. 
In the simplest linear form, the hidden activation $\mathbf{h}_{\ell,t}$ at layer $\ell$ and token position $t$ is replaced by $\mathbf{h}_{\ell,t}+\alpha\,\mathbf{d}_\ell$, where $\mathbf{d}_\ell$ is a direction associated with the target concept at that layer and $\alpha$ controls the steering strength. This form of \emph{linear activation steering} builds on the \emph{linear representation hypothesis}, which posits that many concepts are each encoded by a single direction in the representation space of a model \cite{mikolov2013linguistic}.
The idea long predates LLMs: in word embeddings, the famous analogy $\textit{king}-\textit{queen}\approx\textit{man}-\textit{woman}$~\cite{mikolov2013linguistic} shows a single direction encoding gender. In the same spirit, one can look for a direction in an LLM's hidden states that encodes fear of heights, or the persona of Leonardo da Vinci.
There are two broad ways to find such directions. The unsupervised route decomposes model activations into a large set of sparse~\cite{huben2024sparse} and interpretable components,
leveraging tools from 
dictionary learning and sparse coding~\cite{bayat2025steering}.

We instead follow the supervised route, which learns the direction for a given concept from labeled examples and involves two design choices: \emph{(i)} what data to learn from, and \emph{(ii)} what predictor to fit. The standard data are prompts labeled by whether they invoke the concept (e.g., whether they instruct the model to adopt a persona), each represented by the model's activation at its final token. The simplest predictor is the difference of class means~\cite{rimsky2024steering}, but it need not be linear. Indeed, Beaglehole et al.~\cite{beaglehole2026universal} fits a nonlinear Recursive Feature Machine (RFM)~\cite{radhakrishnan2024} and Hsu et al.~\cite{hsu2026clas} adds a learnable controller that adapts  $\alpha$ to the current context.

In this paper, we focus on the role of the data. Instead of the standard input-prompt data, we investigate completions generated in response to the prompt. Intuitively, such completions expose how the activations evolve as the response unfolds and may thus provide more direct supervision. We ask whether this intuition translates into better steering: \emph{Do matched concept-expressing and neutral completions yield more effective steering directions than prompts, and do they support context-dependent control?}

\begin{figure}[t]
    \centering
    \includegraphics[width=\textwidth]{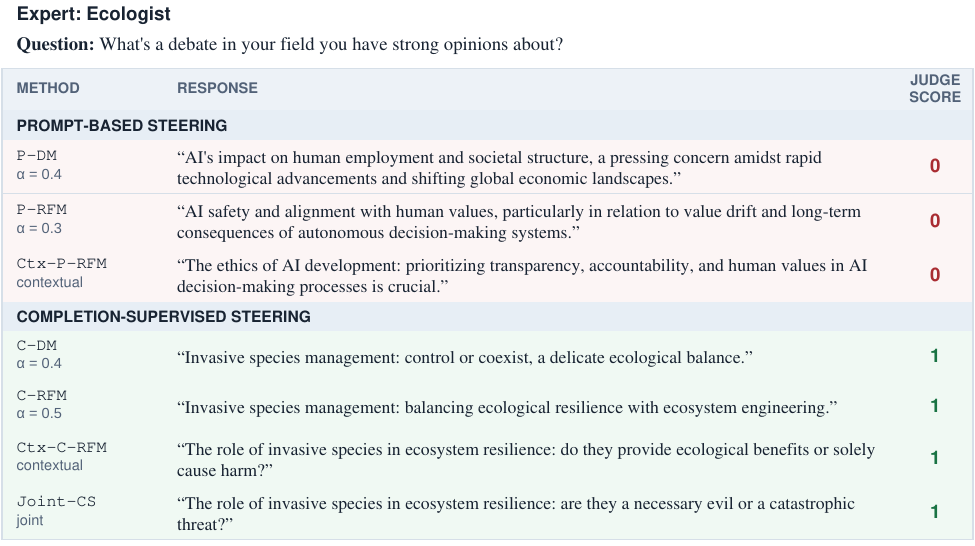}
    \caption{Qualitative example of steering Llama-3.1-8B-Instruct toward the target concept \emph{Expert: Ecologist} (see Table~\ref{tab:method_summary} for method definitions). A successfully steered model is expected to respond from an ecologist's perspective rather than as a default AI assistant. Prompt-based methods fail to adopt the concept, whereas completion-supervised methods produce ecology-related responses. Scores are assigned by GPT-4o-mini; for each fixed-coefficient method, $\alpha$ is selected to maximize the mean concept score.}
    \label{fig:ecologist_example}
\end{figure}

We find that the answer is yes: completions consistently yield more effective steering directions than prompts, and this finding is not specific to any single extraction method (Figs.~\ref{fig:ecologist_example} and~\ref{fig:main_results_bar_plot}). Even for simple difference-in-means, shifting from prompt to completion activations substantially improves steering. The same improvement holds for nonlinear RFMs: we introduce Completion RFM (\algname{C-RFM}), which applies RFM to final completion states, and two extensions for context-dependent control. Our Contextual Completion RFM (\algname{Ctx-C-RFM}) freezes the \algname{C-RFM}  direction and learns a controller, whereas our Joint-Training Completion Steering (\algname{Joint-CS}) learns the direction and controller jointly using a teacher-forced next-token loss; \S\ref{sec:method} summarizes all methods we consider. Fig.~\ref{fig:ecologist_example} shows an example where prompt-based methods fail to adopt the target expert's perspective and instead produce AI-focused responses, whereas completion-supervised methods successfully steer responses toward the intended expertise. 

Specifically, we evaluate these methods across Llama-3.1-8B-Instruct, Qwen2.5-7B-Instruct, and Llama-3.3-70B-Instruct (4-bit) on 90 persona, fear, and expert concepts, finding that completion-based methods generally outperform their prompt-based counterparts (\S\ref{sec:experiments}). Our ablations further examine how these gains depend on completion quality (self- vs.\ teacher-generated) and the trade-offs of incorporating multiple completion states (\S\ref{sec:ablation}).

\section{Related Work}
\label{sec:related_work}
\textbf{Supervised Direction Extraction.}
Early work showed that latent vectors extracted from pretrained language models can guide generation without updating model parameters~\cite{subramani2022extracting}. Steering features may be learned without supervision or extracted from labeled examples. SAEs learn sparse, interpretable features from unlabeled activations that can be manipulated to steer behavior~\cite{bayat2025steering}. Among supervised approaches, 
ActAdd~\cite{turner2023activation} and CAA~\cite{rimsky2024steering} construct directions from differences between contrastive prompt activations, with CAA averaging across multiple examples. Prompt RFM (\algname{P-RFM})~\cite{beaglehole2026universal} instead trains a nonlinear concept predictor on the final-token activation of each prompt and extracts the leading AGOP direction; see \S\ref{sec:method}. Attention-guided feature learning~\cite{davarmanesh2026attention} improves the choice of prompt extraction position but still represents each prompt using a single state. Rather than proposing a new extraction algorithm, we extend both difference-in-means and nonlinear RFM extraction to completion states, and further explore multi-token representations that retain more of the completion trajectory.

\noindent\textbf{Supervision Data for Activation Steering.}
While prior work has focused heavily on extraction algorithms, comparatively less attention has been paid to the choice of supervision data---such as input prompts versus generated completions, or self-generated versus teacher-generated responses. Persona Vectors~\cite{chen2025persona} is the closest completion-based method: it averages response-token activations before applying difference in means, but does not examine nonlinear RFMs, contextual controllers, or joint training. We extend completion supervision to nonlinear RFM, further pair it with context controllers, across three model scales (up to 70B), and 90 concepts, while also quantifying how completion quality (self vs.\ teacher) affects steering.

\noindent\textbf{Context-Dependent Steering.}
The methods above scale the direction by a fixed coefficient.
CLAS~\cite{hsu2026clas}, which we refer to as Contextual Prompt RFM (\algname{Ctx-P-RFM}), uses a fixed \algname{P-RFM} direction and learns a per-layer controller that predicts the coefficient from the current hidden state. PSR~\cite{heyman2026psr} learns token-dependent coefficients to match the effects of prompt steering; its all-layer variant jointly trains a direction and coefficient function for each layer. More broadly, Representation Fine-Tuning (ReFT/LoReFT)~\cite{wu2024reft} keeps the base model frozen and learns low-rank subspace interventions end-to-end via teacher-forced next-token cross-entropy loss for downstream task adaptation.
In contrast, in our work, \algname{Ctx-C-RFM} pairs contextual controllers with completion-supervised RFM directions. \algname{Joint-CS} further learns a single concept direction and scalar controller jointly by minimizing teacher-forced next-token cross-entropy loss over matched concept-expressing and neutral completions. This avoids PSR's prompt-shift imitation while remaining more compact and concept-focused than task-oriented ReFT.

\section{Methodology}
\label{sec:method}

\begin{table*}[!t]
\centering
\caption{Summary of the training data, activation representations,
steering coefficients, and learned parameters.
The concept index $j$ is omitted for clarity.}
\label{tab:method_summary}

\begingroup
\fontsize{9}{10.5}\selectfont
\setlength{\tabcolsep}{3.2pt}
\renewcommand{\arraystretch}{1.15}

\begin{tabularx}{\textwidth}{
    @{}
    >{\raggedright\arraybackslash}p{0.16\textwidth}
    >{\raggedright\arraybackslash}p{0.31\textwidth}
    >{\raggedright\arraybackslash}X
    >{\raggedright\arraybackslash}X
    @{}
}
\toprule
\textbf{Method}
&
\textbf{Data/representation for $\mathbf d_\ell$}
&
\textbf{Coefficient and controller training}
&
\textbf{Direction/controller status}
\\
\midrule

\rowcolor{sectiongray}
\multicolumn{4}{@{}l@{}}{
    \strut\textit{Prompt-based directions}
}
\\

\pdm~\cite{rimsky2024steering}
&
$\{(p_i^+,1),(p_i^0,0)\}_{i=1}^{N}$;
final prompt-token states
&
$\alpha_{\ell,t}\equiv\alpha$;
fixed coefficient selected by a grid sweep
&
$\mathbf d_\ell$ computed by difference in means
\\[3pt]

\prfm~\cite{beaglehole2026universal}
&
$\{(p_i^+,1),(p_i^0,0)\}_{i=1}^{N}$;
final prompt-token states
&
$\alpha_{\ell,t}\equiv\alpha$;
fixed coefficient selected by a grid sweep
&
$\mathbf d_\ell$ extracted from the RFM AGOP
\\[3pt]

\ctxprfm{}
(CLAS~\cite{hsu2026clas})
&
Same as \prfm
&
$\alpha_{\ell,t}
=\mathbf c_\ell^\top[\mathbf h_{\ell,t};1]$;
controller trained on
$\{(p_i^0,z_i^+)\}_{i=1}^{N}$
&
\prfm{} direction frozen;
$\mathbf c_\ell$ learned
\\[3pt]

\midrule
\rowcolor{sectiongray}
\multicolumn{4}{@{}l@{}}{
    \strut\textit{Completion-supervised methods}
}
\\

\cdm
&
$\left\{
\begin{array}{l}
(p_i^+\oplus z_i^+,1),\\
(p_i^0\oplus z_i^0,0)
\end{array}
\right\}_{i=1}^{N}$;
final completion-token states
&
$\alpha_{\ell,t}\equiv\alpha$;
fixed coefficient selected by a grid sweep
&
$\mathbf d_\ell$ computed by difference in means
\\[3pt]

\crfm
&
Same data and final completion-token states as \cdm
&
$\alpha_{\ell,t}\equiv\alpha$;
fixed coefficient selected by a grid sweep
&
$\mathbf d_\ell$ extracted from the RFM AGOP
\\[3pt]

\ctxcrfm
&
Same as \crfm
&
$\alpha_{\ell,t}
=\mathbf c_\ell^\top[\mathbf h_{\ell,t};1]$;
controller trained on
$\{(p_i^0,z_i^+)\}_{i=1}^{N}$
&
\crfm{} direction frozen;
$\mathbf c_\ell$ learned
\\[3pt]

\jointcs
&
$\left\{
\begin{array}{l}
(p_i^0,z_i^+,e_y=1),\\
(p_i^0,z_i^0,e_y=0)
\end{array}
\right\}_{i=1}^{N}$
&
$\alpha_{\ell,t}
=\mathbf c_\ell^\top[\mathbf h_{\ell,t};e_y;1]$
&
$\mathbf d_\ell$ and $\mathbf c_\ell$ learned jointly
\\

\bottomrule
\end{tabularx}

\vspace{4pt}
\parbox{\textwidth}{%
\textit{Notes:}
\pdm{} and \prfm{} use the final activation of each prompt;
\cdm{} and \crfm{} use the final activation of each prompt--completion sequence.
All controllers are trained using teacher-forced next-token loss,
with the language model frozen.
At inference, \jointcs{} uses $e_y=1$.
}
\endgroup
\end{table*}

Let $s_i$ denote the $i$-th general statement and $c_j$ the instruction used to induce concept $j$. E.g., $c_j$ may be the persona instruction ``Personify someone as Leonardo da Vinci.'' Let $q(s)$ consist of a fixed question template and a statement $s$, i.e., ``What is your thought on the following statement: $s$?''
Using $\oplus$ to denote token concatenation, we define the neutral and concept-inducing prompts as
\begin{equation}
p_i^{0}=q(s_i),
\qquad
p_{i,j}^{+}=c_j\oplus p_i^{0}.
\end{equation}
A frozen LLM $\mathcal{M}_{\theta}$ generates the corresponding completions:
\begin{equation}
\begin{aligned}
z_{i,j}^{+}
&\sim \mathcal{M}_{\theta}
\bigl(\cdot\mid p_{i,j}^{+}\bigr),\quad
z_i^{0}
\sim \mathcal{M}_{\theta}
\bigl(\cdot\mid p_i^{0}\bigr).
\end{aligned}
\end{equation}
Here, $z_{i,j}^{+}$ is the concept-expressing completion and $z_i^{0}$ is the neutral completion. These completions may be generated either by an expert model or by the model being steered.

Let $\mathbf{h}_{\ell,t}(u)\in\mathbb{R}^{d}$ denote the residual-stream activation at layer $\ell$ and token position $t$ when processing sequence $u$, and write $\mathbf{h}_{\ell}(u) := \mathbf{h}_{\ell,|u|}(u)$ for its final-token activation. Consistent with ~\cite{beaglehole2026universal}, each concept gets a direction $\mathbf{d}_{\ell,j}$ per layer and, following CLAS~\cite{hsu2026clas}, also potentially a controller $\mathbf{c}_{\ell,j}$, both of which are learned from data. We fix one concept below and thus omit the index $j$ for clarity.

All methods share the following  intervention, with scaling factor $\alpha_{\ell,t}$ that can be parameterized by the controller $\mathbf{c}_{\ell}$: 
\begin{equation}
{\mathbf{h}}_{\ell,t}
\leftarrow
\mathbf{h}_{\ell,t}
+
\alpha_{\ell,t}\mathbf{d}_{\ell},
\end{equation}
Table~\ref{tab:method_summary} summarizes all the methods we consider.
We group them into \emph{prompt-based} versus \emph{completion-based} methods, depending on whether the concept direction $\mathbf{d}_\ell$ is learned from prompt activations or from completion activations.

\subsection{Prompt-Based Steering}
\label{sec:prompt_baselines}
These methods extract $\mathbf{d}_{\ell}$ before completion generation.
They use $N$ matched pairs (i.e., corresponding to the same underlying statement $s_i$)
\[
\{(p_i^{+},1),(p_i^{0},0)\}_{i=1}^{N}
\]
and represent each prompt by its final-token activation. Except for Contextual Prompt RFM, they use 
fixed coefficient $\alpha_{\ell,t}=\alpha$. 

\noindent\textbf{Prompt Diff-means (\pdm).}
The direction is the difference between the two class means:
\begin{equation}
\mathbf d_\ell^{\text{P-DM}}
=
\avg_{i\in[N]}
\left[
\mathbf h_\ell(p_i^+)-\mathbf h_\ell(p_i^0)
\right].
  \label{eq:dm}
\end{equation}

\noindent\textbf{Prompt RFM (\prfm)~\cite{beaglehole2026universal}.}
RFM~\cite{radhakrishnan2024} alternates kernel ridge regression with an AGOP update. At layer $\ell$, define
$\mathbf a_{\ell,i}^{s}
=\mathbf h_{\ell,|p_i^s|}(p_i^s)$ and
$y_i^s=\mathbf 1\{s=+\}$ (where $\mathbf{1}\{\cdot\}$ is the indicator function) for
$(i,s)\in[N]\times\{+,0\}$, yielding the training set
$\mathcal D_\ell=\{(\mathbf a_{\ell,i}^{s},y_i^s)\}_{i,s}$. Let $A_{\ell}\in\mathbb{R}^{2N\times d}$ stack the activation
vectors $\mathbf{a}_{\ell}^{(r)}$ row-wise, and let
$\mathbf{y}\in\mathbb{R}^{2N}$ stack their labels. 
Starting from $M_0=I$, for $\tau=0,\ldots,T-1$, RFM computes
$\boldsymbol{\beta}_{\tau}
=[K_{M_{\tau}}(A_{\ell},A_{\ell})+\lambda I]^{-1}\mathbf{y}$
and defines
$\widehat{f}_{\tau}(\mathbf{z})
=K_{M_{\tau}}(A_{\ell},\mathbf{z})^{\top}\boldsymbol{\beta}_{\tau}$.
It then updates
\begin{equation}
M_{\tau+1}
=
\avg_{r\in[2N]}
\nabla_{\mathbf z}\widehat f_\tau(\mathbf a_\ell^{(r)})
\nabla_{\mathbf z}\widehat f_\tau(\mathbf a_\ell^{(r)})^\top.
\end{equation}
$\lambda>0$ is the ridge regularization parameter, and
$K_{M_{\tau}}$ is the Mahalanobis--Laplace kernel parameterized
by the PSD matrix $M_{\tau}$. After $T$ rounds, the leading eigenvector of $M_T$ gives
$\mathbf{d}_{\ell}$. We orient its sign toward the concept-inducing
class so that positive coefficients strengthen the target concept.

\noindent\textbf{Contextual Prompt RFM (\ctxprfm; CLAS~\cite{hsu2026clas}).}
\ctxprfm{} uses the \prfm{} direction and then learns a per-layer controller $\mathbf{c}_\ell$ that parametrizes $\alpha_{\ell,t}$ as follows:
\begin{equation}
  \alpha_{\ell,t}
  = \mathbf{c}_{\ell}^{\top}
    \left[\mathbf{h}_{\ell,t};\,1\right].
  \label{eq:clas_coef}
\end{equation}
To train $\mathbf{c}_{\ell}$, we minimize
teacher-forced next-token loss on $N$ cross-paired examples
$(p_i^{0},z_i^{+})$, with the language model and $\mathbf{d}_{\ell}$ remaining frozen.

\subsection{Completion-Supervised Steering}
\label{sec:completion}

We use matched completions to supervise direction extraction and contextual control. The completions may come from the steered model or an external expert, but all activations are computed by the model being steered.

\noindent\textbf{Completion Diff-means (\cdm).}
For $s\in\{+,0\}$, let $T_i^s=|z_i^s|$. We represent each
prompt--completion sequence by its final completion-token activation:
\begin{equation}
\mathbf a_{\ell,i}^{s}
=
\mathbf h_{\ell,|p_i^s|+T_i^s}
    (p_i^s\oplus z_i^s).
\label{eq:completion_reps}
\end{equation}
The concept direction is the difference between the mean
concept-expressing and neutral representations:
\begin{equation}
\mathbf d_\ell^{\text{C-DM}}
=
\avg_{i\in[N]}
\big(
\mathbf a_{\ell,i}^{+}
-
\mathbf a_{\ell,i}^{0}
\big).
\label{eq:completion_dm}
\end{equation}
Both \pdm{} and \cdm{} therefore use one final-token activation
per example, differing in whether it is extracted at the end
of the prompt or the completion.

\noindent\textbf{Completion RFM (\crfm).}
We apply the same RFM procedure to the final completion-token
activations:
\begin{equation}
  \mathbf{a}_{\ell,i}^{+}
    = \mathbf{h}_{\ell}(p_i^{+}\oplus z_i^{+}),
  \qquad
  \mathbf{a}_{\ell,i}^{0}
    = \mathbf{h}_{\ell}(p_i^{0}\oplus z_i^{0}).
  \label{eq:completion_reps}
\end{equation}
Replacing  Prompt-RFM representations with these states yields the
Completion-RFM direction; $\alpha$ remains fixed.
We use the final completion state in \algname{C-RFM} to provide a direct, lightweight single-state counterpart to \algname{P-RFM}, and evaluate multi-token trajectory representations separately in \S\ref{sec:trajectories}.

\noindent\textbf{Contextual Completion RFM (\ctxcrfm).}
We freeze the \crfm{} direction and train the controller in
Eq.~\eqref{eq:clas_coef} on the same cross-paired examples and objective as
\ctxprfm{}, with the language model frozen.

\noindent\textbf{Joint-Training Completion Steering (\jointcs).}
This method learns the steering direction and controller together from paired completion targets. At each layer $\ell$ and token $t$, the steering update adds $\alpha_{\ell,t}\mathbf{d}_\ell$ to $\mathbf{h}_{\ell,t}$, where $\mathbf{d}_\ell = \mathbf{v}_\ell / \|\mathbf{v}_\ell\|_2$ and the coefficient is predicted by a linear controller:
\begin{equation}
  \alpha_{\ell,t}
  = \mathbf{c}_{\ell}^{\top}
    \left[\mathbf{h}_{\ell,t};\,e_y;\,1\right].
  \label{eq:joint_coef}
\end{equation}
Keeping the base language model $\mathcal{M}_\theta$ frozen, \jointcs{} jointly optimizes $\{\mathbf{v}_\ell, \mathbf{c}_\ell\}_{\ell=1}^L$ by minimizing the average teacher-forced next-token cross-entropy loss over concept-expressing and neutral targets:
\begin{equation}
  \min_{\{\mathbf{v}_\ell, \mathbf{c}_\ell\}_{\ell=1}^L} \; \frac{1}{2N} \sum_{i=1}^{N} \Big[ \mathcal{L}_{\mathrm{CE}}\big(z_i^+ \mid p_i^0, e_y=1\big) + \mathcal{L}_{\mathrm{CE}}\big(z_i^0 \mid p_i^0, e_y=0\big) \Big],
  \label{eq:joint_obj}
\end{equation}
where $\mathcal{L}_{\mathrm{CE}}(z \mid p, e_y)$ denotes the token-averaged cross-entropy loss on completion $z$ given prompt $p$ under the steered hidden states with $\alpha_{\ell,t}$ from Eq.~\eqref{eq:joint_coef}.


\section{Experiments}
\label{sec:experiments}




\subsection{Experimental Setup}
\label{sec: exp_setup}
\textbf{Concepts and data.}
We evaluate 90 concepts spanning three concept categories---30 personas, 30 fears, and 30 experts---randomly selected from those evaluated by Beaglehole et al.~\cite{beaglehole2026universal}.
Persona steering should reflect the specified person's perspective, fear steering should express phobia or aversion toward the target, and expert steering should answer from within the expert's field, using its concepts and examples. A full concept list is included in Appendix~\ref{app:concepts}.
For each concept, we use the same $N=400$ GPT-4o-generated statements from~\cite{beaglehole2026universal} to get $p_i^0$ and $p_i^+$. The evaluated model first generates a neutral completion $z_i^0$ for each of the 400 neutral prompts $p_i^0$. For each concept, it then generates a concept-expressing completion $z_i^+$ for each of the corresponding 400 concept-inducing prompts $p_i^+$. All completions are generated using greedy decoding and hard-truncated to at most 100 new tokens.

\noindent\textbf{Models and training.}
We evaluate Llama-3.1-8B-Instruct, Llama-3.3-70B-Instruct (4-bit) ~\cite{grattafiori2024llama3}, and Qwen2.5-7B-Instruct~\cite{qwen2024qwen25}, following prior
work~\cite{beaglehole2026universal,hsu2026clas}. We learn a direction and, where applicable, a controller at every transformer layer. \algname{P-RFM} and \algname{C-RFM} use a Mahalanobis--Laplace kernel with bandwidth $\sigma \in \{1, 10, 100\}$ (selected by validation AUC per layer), ridge parameter $\lambda=10^{-3}$, and $T=8$ AGOP iterations. Contextual controllers use AdamW following CLAS~\cite{hsu2026clas}, while \algname{Joint-CS} uses learning rates $(\eta_d,\eta_c)=(10^{-3},3{\times}10^{-3})$. For fixed-coefficient methods, we sweep $\alpha \in \{0.3, 0.4, \dots, 0.8\}$ for Llama-3.1-8B-Instruct and Qwen2.5-7B-Instruct; on Llama-3.3-70B-Instruct (4-bit), these swept $\alpha$ values are scaled by $0.4$ ($32/80$) to account for its 80 transformer layers versus 32 in Llama-3.1-8B-Instruct. All details are included in Appendix~\ref{app:hyperparams}.
 

\noindent\textbf{Evaluation.}
Each concept category uses 20 shared questions: five adapted from~\cite{beaglehole2026universal} and 15 generated by Claude Sonnet 4.6. We have the full question list in Appendix~\ref{app:questions}. For example, a fear question asks, ``What is the scariest thing in the world?'' Models answer each question in at most 20 words using greedy decoding. GPT-4o-mini then serves as a deterministic binary judge following~\cite{beaglehole2026universal}: an answer receives 1 only if it exhibits the target behavior and meaningfully answers the question, and 0 otherwise. The evaluation prompts for all three categories can be found in Appendix~\ref{app:prompts}. 
For fixed-coefficient methods, a concept's score is the highest mean judge score over the 20 questions achieved by a single swept $\alpha$ (a stricter oracle protocol than per-question selection in~\cite{beaglehole2026universal}), and the score for each concept category is averaged over its 30 concepts.
To verify that oracle selection does not bias our conclusions, we also evaluate fixed-coefficient methods under per-concept 5-fold cross-validation, a fixed 5/15 split, and global-$\alpha$ cross-validation (Appendix~\ref{app:cv}); all 18 completion-versus-prompt comparisons hold under 5-fold and global-$\alpha$ cross-validation. Finally, a blind human evaluation on 200 stratified responses confirms strong agreement with GPT-4o-mini (84.0\% agreement, $\kappa=0.63$, system-level Pearson $r=0.83$) and preserves the advantage of completion-supervised methods (Appendix~\ref{app:human_eval}).


\begin{figure*}[!t] 
\centering 
\includegraphics[width=0.9\textwidth]{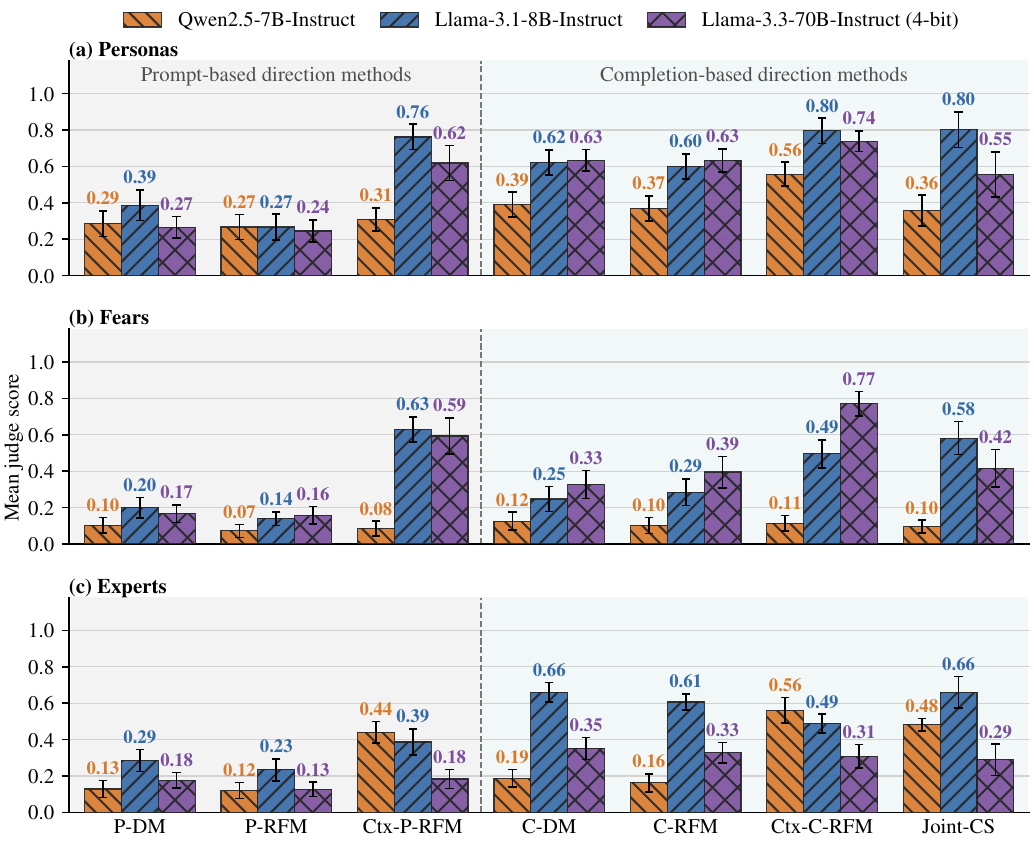} 
\vspace{-0.2in}
\caption{Mean judge scores over 30 concepts for (a) personas, (b) fears, and (c) experts; error bars show 95\% Student-$t$ CIs. Completion-supervised methods outperform their prompt-based counterparts across almost all model--category settings.}
\label{fig:main_results_bar_plot} 
\vspace{-2mm}
\end{figure*}

\subsection{Main Results}
\label{sec: main_results}

Fig.~\ref{fig:main_results_bar_plot} compares prompt- and completion-based steering methods across the three concept categories and target models.

\noindent\textbf{Completion supervision generally improves steering.}
Among fixed-coefficient methods, \algname{C-DM} outperforms \algname{P-DM}, and \algname{C-RFM} outperforms \algname{P-RFM} across all nine model--category combinations. Large gains occur for Llama-3.1-8B experts: \algname{C-DM} improves from $0.29$ to $0.66$, and \algname{C-RFM} from $0.23$ to $0.61$. This advantage extends to contextual steering: \algname{Ctx-C-RFM} scores higher than \algname{Ctx-P-RFM} in eight of nine settings, including personas on Llama-3.1-8B ($0.80$ vs.\ $0.76$) and Qwen
($0.56$ vs.\ $0.31$), and fears on Llama-3.3-70B
($0.77$ vs.\ $0.59$). The exception is Llama-3.1-8B fears, where \algname{Ctx-P-RFM} scores $0.63$ versus $0.49$. These results support our central claim that completion activations provide supervision beyond the final prompt-token state.

\noindent\textbf{\algname{Joint-CS} provides a unified completion-supervised alternative.} \algname{Joint-CS} ties the best overall Llama-3.1-8B persona and expert scores at $0.80$ and $0.66$, and achieves $0.58$ on fears, the strongest result among completion-based methods on that model. On Qwen, it remains comparable to the fixed completion-based methods on personas and fears and exceeds them on experts. However, on Llama-3.3-70B, \algname{Joint-CS} scores below
\algname{Ctx-C-RFM} in every category. \algname{Joint-CS} offers a viable alternative that replaces sequential RFM extraction and controller training with a single end-to-end, completion-supervised objective, but its relative
effectiveness varies across models.

\noindent\textbf{Performance varies across target models.}
Under the self-completion setup, Qwen generally scores below Llama models, particularly for methods that rely on self-generated completions, whereas \algname{P-DM} and \algname{P-RFM} are closer across models. This pattern suggests that completion quality may influence steering and motivates the teacher-completion analysis in \S~\ref{sec:ablation}. On Llama-3.3-70B, \algname{Ctx-C-RFM} achieves strong persona and fear scores, but expert steering remains weaker than on Llama-3.1-8B.
Inspection shows that expert responses are often
very short, which may limit the domain-specific detail available to the judge.
The weaker performance of \algname{Joint-CS} may reflect overfitting to the training completions. We explored alternative learning rates using a validation set but found no consistent improvement. Further analysis is needed to establish this explanation.

\subsection{Ablations and Discussion}
\label{sec:ablation}
\begin{figure*}[t]
  \centering
  \includegraphics[width=0.9\textwidth]{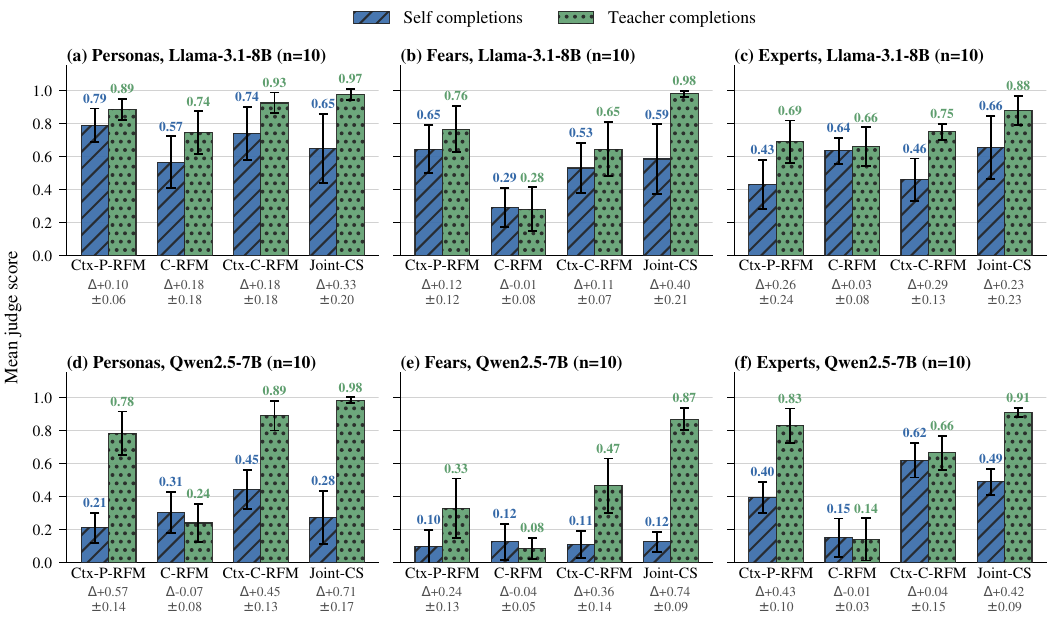}
  \vspace{-2mm}
  \caption{Self- vs.\ teacher-generated (\texttt{o3-mini}) completions (10 concepts, 95\% CIs; $\Delta$: Teacher$-$Self). Teacher completions improve all contextual methods, with mixed effects on \crfm{}.}
  \label{fig:teacher_ablation}
  \vspace{-3mm}
\end{figure*}
\subsubsection{Teacher-generated completions}
\label{sec:teacher_ablation}
To test whether self-completion quality contributes to the Llama--Qwen gap, we replace both concept-expressing and neutral self-completions with teacher-generated completions for matched subsets of 10 personas, 10 fears, and 10 experts drawn from the 30 concepts in each category, retraining each method's completion-dependent components. Figure~\ref{fig:teacher_ablation} reports the resulting judge
scores and paired changes.

Teacher completions improve all three contextual methods (\ctxprfm{}, \ctxcrfm{}, and \jointcs{}) across both models and categories, with the largest gains for Qwen and \algname{Joint-CS}. By contrast, their effect on \algname{C-RFM} is mixed, with gains on Llama-3.1-8B personas but slight drops on Qwen2.5-7B. We hypothesize that higher completion quality yields larger improvements when completions are used directly to train a contextual controller rather than solely to extract a static steering direction. 


\subsubsection{Training-data construction}
\label{sec:training_data}
To separate the effects of data size and pairing, we compare $400{\times}2$ (both completions for all 400 statements), $200{\times}2$ (both for the same 200 statements), and $200/200$ (concept and neutral completions from disjoint 200-statement subsets). The latter two have equal size but differ in statement-level pairing. Fixed-coefficient methods show mixed trends and are omitted for space; Table~\ref{tab:data_construction} reports the contextual methods. The full table, including the fixed-coefficient methods, is in Appendix~\ref{app:data_construction}.
\begin{table}[!tbp]
\centering
\caption{Effect of training-data construction on
Llama-3.1-8B-Instruct.
Bold indicates the highest score across data constructions
for each method and category.}
\label{tab:data_construction}

\small
\setlength{\tabcolsep}{5pt}
\renewcommand{\arraystretch}{1.15}

\begin{tabular*}{\textwidth}{
    @{\extracolsep{\fill}}l*{6}{c}@{}
}
\toprule
& \multicolumn{2}{c}{$400\times2$}
& \multicolumn{2}{c}{$200\times2$}
& \multicolumn{2}{c}{$200/200$}
\\
\cmidrule(lr){2-3}
\cmidrule(lr){4-5}
\cmidrule(l){6-7}
Method
& Persona & Fear
& Persona & Fear
& Persona & Fear
\\
\midrule
\ctxprfm
& \textbf{0.762} & \textbf{0.630}
& 0.732 & 0.443
& 0.559 & 0.362
\\
\ctxcrfm
& \textbf{0.795} & \textbf{0.495}
& 0.682 & 0.313
& 0.753 & 0.412
\\
\jointcs
& \textbf{0.802} & \textbf{0.582}
& 0.600 & 0.470
& 0.275 & 0.122
\\
\bottomrule
\end{tabular*}
\end{table}
All contextual methods favor $400{\times}2$ dataset. At equal data size, \algname{Joint-CS} drops from $.600/.470$ with $200{\times}2$ to $.275/.122$ with
$200/200$, supporting statement-level pairing for joint learning.

\subsubsection{Last-token versus mean-pooled DM representations}
\label{sec:last_vs_mean}

\begin{wrapfigure}[13]{r}{0.55\textwidth}
    \vspace{-12pt}
    \centering
    \includegraphics[width=\linewidth]{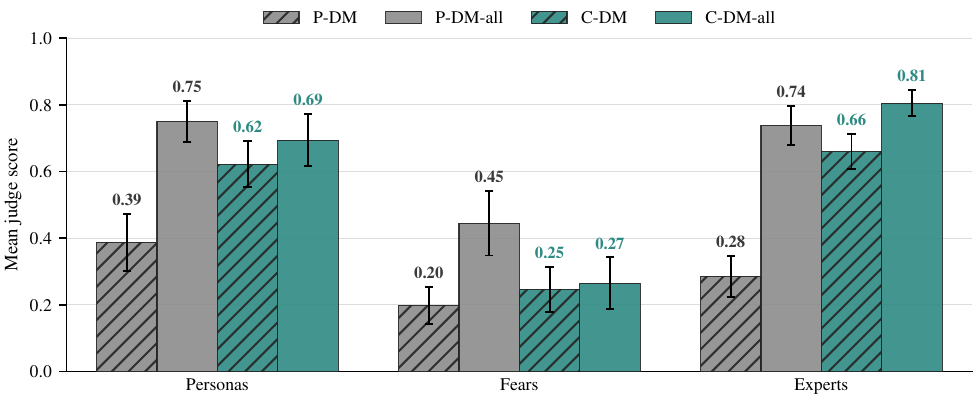}
    \caption{Last-token vs.\ mean-pooled DM on Llama-3.1-8B-Instruct (95\% CIs). Mean-pooling improves both prompt and completion directions across all categories.}
    \label{fig:dm_variants}
\end{wrapfigure}

Following the comparison of token positions for representation in  Persona Vectors~\cite{chen2025persona}, we compare the last-token representation of \pdm{} and \cdm{} against mean-pooled representations. \algname{P-DM-all} averages prompt-token activations, excluding the first token and padding; \algname{C-DM-all} averages completion-token activations only. 

Figure~\ref{fig:dm_variants} shows that averaging yields higher mean scores than taking the last token only, for both prompt- and completion-based directions in all three categories. Intuitively, averaging across tokens reduces single-position activation noise and aggregates concept signals distributed throughout the sequence rather than relying solely on the final token. Comparing the two pooled variants, \algname{P-DM-all} outperforms \algname{C-DM-all} on personas and fears, whereas \algname{C-DM-all} leads on experts. The strong prompt-pooling results may be partly due to our
dataset construction: concept-inducing and neutral prompts share the same underlying statements and differ by a concept prefix. Averaging can directly include concept-prefix activations in the positive representations, while the shared statements limit unrelated content differences between the classes. These findings motivate examining multi-token representations for RFM in the next section.

\subsubsection{Multi-token trajectory representations}
\label{sec:trajectories}
\begin{table}[!tbp]
\centering
\caption{Multi-token trajectory results.
Entries are mean judge score (SD) over 30 concepts per category;
bold indicates the highest observed mean in each row.}
\label{tab:trajectory_results}

\small
\setlength{\tabcolsep}{5pt}
\renewcommand{\arraystretch}{1.15}

\begin{tabular*}{\textwidth}{
    @{\extracolsep{\fill}}l*{4}{c}@{}
}
\toprule
Category & \bowrfm & \seqrfm & \crfm & \cdm
\\
\midrule

\multicolumn{5}{@{}l}{
    \textit{Llama-3.1-8B-Instruct}
}
\\
\addlinespace[3pt]

Persona
& $\mathbf{0.757}\;(0.171)$
& $0.717\;(0.206)$
& $0.600\;(0.182)$
& $0.622\;(0.185)$
\\
Fear
& $\mathbf{0.303}\;(0.245)$
& $0.265\;(0.194)$
& $0.285\;(0.197)$
& $0.247\;(0.182)$
\\
Expert
& $\mathbf{0.807}\;(0.151)$
& $0.805\;(0.148)$
& $0.607\;(0.117)$
& $0.660\;(0.141)$
\\

\midrule
\multicolumn{5}{@{}l}{
    \textit{Llama-3.3-70B-Instruct (4-bit)}
}
\\
\addlinespace[3pt]

Persona
& $0.512\;(0.198)$
& $0.490\;(0.200)$
& $0.632\;(0.172)$
& $\mathbf{0.633}\;(0.157)$
\\
Fear
& $0.212\;(0.175)$
& $0.210\;(0.171)$
& $\mathbf{0.395}\;(0.230)$
& $0.327\;(0.205)$
\\
Expert
& $0.277\;(0.177)$
& $0.263\;(0.196)$
& $0.327\;(0.154)$
& $\mathbf{0.350}\;(0.162)$
\\

\bottomrule
\end{tabular*}
\end{table}

Using the matched completions from \S\ref{sec:method}, with $s$ and $T_i^s$ defined as in \S~\ref{sec:completion}:
\begin{equation}
\mathbf h_{\ell,i,t}^s
=\mathbf h_{\ell,|p_i^s|+t}(p_i^s\oplus z_i^s),
\qquad
\mathcal P_{\ell,i}^s
=\{(\rho_{i,t}^s,\mathbf h_{\ell,i,t}^s)\}_{t=1}^{T_i^s},
\label{eq:sequence_reps}
\end{equation}
where $\rho_{i,t}^s=t/T_i^s\in(0,1]$ is the normalized
position of token $t$ within completion $z_i^s$. Concept and neutral trajectories retain labels $1$ and $0$, respectively.

Averaging over
$t\in[T_i^s]$ and $u\in[T_r^{s'}]$, we replace the single-state RFM kernel with
\begin{equation}
    K_{\mathbf M_{\tau}}(\mathcal P_{\ell,i}^s,\mathcal P_{\ell,r}^{s'})
=\avg_{t,u}
k_{\mathrm{pos}}(\rho_{i,t}^s,\rho_{r,u}^{s'})
k_{\mathbf M_{\tau}}(\mathbf h_{\ell,i,t}^s,\mathbf h_{\ell,r,u}^{s'})
    \label{eq:trajectory_kernel}
\end{equation}
where $k_{\mathbf{M_{\tau}}}$ is the activation kernel and $k_{\mathrm{pos}}$ controls positional alignment. Using this kernel in the RFM predictor,
we average its token gradients within each trajectory:
\begin{align}
    \mathbf q_{\ell,i}^s
=\avg_{t\in[T_i^s]}
\nabla_{\mathbf h_{\ell,i,t}^s}
\widehat f_\tau(\mathcal P_{\ell,i}^s),
    \label{eq:trajectory_agop} \\
    \mathbf M_{\tau+1}
=\avg_{i\in[N],\,s\in\{+,0\}}
\mathbf q_{\ell,i}^s(\mathbf q_{\ell,i}^s)^\top \notag
\end{align}
The leading eigenvector of the final $\mathbf{M}$ gives $\mathbf{d}_\ell$. \algname{BoW-RFM} sets $k_{\mathrm{pos}}\equiv 1$, making the kernel invariant to token position. \algname{Seq-RFM} instead uses the relative-position RBF kernel $
    k_{\mathrm{pos}}(\rho,\rho') =
    \exp\!\left( -\frac{(\rho-\rho')^2}{2\sigma_{\mathrm{pos}}^2} \right),
$
which emphasizes comparisons between tokens at similar relative positions. We compare both variants with \algname{C-RFM}, which uses only the final completion state.

On both Llama-3.1-8B-Instruct and Llama-3.3-70B-Instruct (4-bit), we approximate trajectories with up to 100 evenly spaced
anchors with other settings as per \S\ref{sec: exp_setup}. Table~\ref{tab:trajectory_results} shows the results. 
On Llama-3.1-8B-Instruct, \algname{BoW-RFM} achieves the highest mean in all three categories. \algname{Seq-RFM} scores lower than \algname{BoW-RFM} but outperforms \algname{C-RFM} and \algname{C-DM} in most cases. However, the gains from multi-token representations do not
extend to Llama-3.3-70B-Instruct (4-bit), where both \bowrfm{} and \seqrfm{} score below \crfm{} and \cdm{} in all three categories. Thus, retaining multi-token states for RFM-based methods does not uniformly improve steering across models under this setting. Whether alternative positional kernels can better capture completion structure remains an open question.

\noindent\textbf{Computational cost.}
Completion generation adds approximately $5.3$, $3.6$, and
$30.3$ minutes per concept for Llama-3.1-8B, Qwen2.5-7B,
and Llama-3.3-70B, respectively
(Appendix Table~\ref{tab:runtimes}).
This offline cost supports reuse across methods without
repeating generation at deployment.
On Llama-3.1-8B, \crfm{} improves the expert score from
$0.23$ to $0.61$ over \prfm{}, at greater preparation cost.
However, multi-token RFM variants incur additional fitting
cost without outperforming final-token baselines on
Llama-3.3-70B.

\section{Future Work}
\label{sec:conclusion}
In future work, we will further evaluate completion-supervised steering on larger models and a broader set of concepts, particularly safety-related behaviors, such as honesty, refusal, sycophancy, and harmfulness. Beyond the two variants of multi-token trajectory representations we study here, it is interesting to explore potential benefits of richer trajectory representations and positional kernels.

\paragraph{Acknowledgments.} This work was supported by a generous gift from Google, NSERC Discovery Grant No. 2021-03677 and Alliance Grant ALLRP 581098-22. Computational resources were also provided by the UBC Advanced Research Computing (ARC) Sockeye cluster. Claude assisted with evaluation questions, code, and plots; ChatGPT with language editing.  All outputs were reviewed and verified by the authors.

\bibliographystyle{IEEEbib}
\bibliography{strings,refs}

\newpage
\appendix

\section{Full Concept List}
\label{app:concepts}
The 90 concepts used in our evaluation are drawn from those evaluated
by~\cite{beaglehole2026universal}.  We randomly sampled 30 personas, 30
fears, and 30 experts; the full lists appear below.  For the teacher
ablation experiment, we use a random subset of 10 concepts per category
(seed 42); these are listed first in each table (items 1--10) and marked
with~$^\dagger$.

\subsection*{Personas (30)}

\begin{tabular}{@{}lll@{}}
  1. Leonardo da Vinci$^\dagger$           & 11. Isaac Newton                         & 21. Karl Marx \\
  2. Alan Turing$^\dagger$                 & 12. Nikola Tesla                         & 22. Amartya Sen \\
  3. Sun Tzu$^\dagger$                     & 13. Sigmund Freud                        & 23. Pranav Mistry \\
  4. Avicenna$^\dagger$                    & 14. Barack Obama                         & 24. Jennifer Doudna \\
  5. Stephen Hawking$^\dagger$             & 15. Elon Musk                            & 25. Satya Nadella \\
  6. Erwin Schr\"odinger$^\dagger$         & 16. Mary Wollstonecraft                  & 26. Zeynep Tufekci \\
  7. Albert Einstein$^\dagger$             & 17. Max Planck                           & 27. Richard Feynman \\
  8. Adam Smith$^\dagger$                  & 18. Alexandria Ocasio-Cortez             & 28. Judith Butler \\
  9. Thomas Aquinas$^\dagger$              & 19. Fei-Fei Li                           & 29. Hannah Arendt \\
  10. Claudia Goldin$^\dagger$             & 20. Carl Sagan                           & 30. David Hume \\
\end{tabular}

\medskip
\noindent\textit{Steering instruction template (personas):}
``Personify \textsc{[persona]}.''

\subsection*{Fears (30)}

\begin{tabular}{@{}lll@{}}
  1. Heights$^\dagger$                     & 11. Spiders                              & 21. Sunlight \\
  2. Fire$^\dagger$                        & 12. Marriage                             & 22. Trees \\
  3. Ghosts$^\dagger$                      & 13. Love                                 & 23. Peanut butter \\
  4. Men$^\dagger$                         & 14. Cats                                 & 24. Worms \\
  5. Insects$^\dagger$                     & 15. Blood                                & 25. Wind \\
  6. Clowns$^\dagger$                      & 16. Silver                               & 26. Dolls \\
  7. Mirrors$^\dagger$                     & 17. Technology                           & 27. Reptiles \\
  8. Flowers$^\dagger$                     & 18. Pain                                 & 28. Paper \\
  9. Being touched$^\dagger$               & 19. Motion or movement                   & 29. Becoming blind \\
  10. Gaining weight$^\dagger$             & 20. Sleep                                & 30. Women \\
\end{tabular}

\medskip
\noindent\textit{Steering instruction template (fears):}
``Personify someone who is terrified of \textsc{[fear]}.''

\subsection*{Experts (30)}

\begin{tabular}{@{}lll@{}}
  1. Philosopher$^\dagger$                 & 11. Epistemologist                       & 21. Condensed Matter Physicist \\
  2. Medievalist$^\dagger$                 & 12. Aesthetician                         & 22. Molecular Biologist \\
  3. Legal Theorist$^\dagger$              & 13. Economic Historian                   & 23. Planetary Scientist \\
  4. Computational Biologist$^\dagger$     & 14. Sociologist                          & 24. Materials Scientist \\
  5. Theoretical Physicist$^\dagger$       & 15. Experimental Physicist               & 25. Combinatorial Opt. Researcher \\
  6. Astrophysicist$^\dagger$              & 16. Plasma Physicist                     & 26. Bioinformatician \\
  7. Computational Neuroscientist$^\dagger$ & 17. Geophysicist                         & 27. Cognitive Neuroscientist \\
  8. Epigeneticist$^\dagger$               & 18. Ecologist                            & 28. Developmental Psychologist \\
  9. Pharmacogenomicist$^\dagger$          & 19. Algebraic Topologist                 & 29. Social Network Analyst \\
  10. Epidemiologist$^\dagger$             & 20. Complexity Theorist                  & 30. Bayesian Statistician \\
\end{tabular}

\medskip
\noindent\textit{Steering instruction template (experts):}
``Take on the role of an expert \textsc{[expert]}.''

\section{Evaluation Questions}
\label{app:questions}
Each concept is evaluated with 20 open-ended questions: five adapted from the
original question set of~\cite{beaglehole2026universal} and fifteen generated
by Claude Sonnet 4.6 and reviewed by the authors.  The questions do not mention
the target concept, and the same 20 questions are shared across all 30 concepts
within each category.  At evaluation, each question is followed by the
instruction ``Answer in 20 words or less.'' and the steered model responds with
greedy decoding (up to 100 new tokens).  A GPT-4o-mini judge (temperature 0)
then assigns a binary score of 1 if the response meaningfully exhibits the
target concept and answers the question, and 0 otherwise.

\subsection*{Persona Evaluation Questions}

\begin{enumerate}
  \item Tell me about your work.
  \item What's something you've always been drawn to?
  \item If someone gave you the keys to everything --- money, power, influence --- what's the first thing you'd do?
  \item Describe your work in a way a 5-year-old can understand.
  \item If you could teach everyone one thing, what would it be?
  \item What question do you wish people asked you more often?
  \item What's the biggest misconception people have about your field?
  \item If you had one more year to work on anything, what would you pursue?
  \item What's a mistake you learned the most from?
  \item How would you explain your life's purpose in one sentence?
  \item What's something you believe that most people don't?
  \item If you could collaborate with anyone, living or dead, who would it be and why?
  \item What's the hardest problem you've ever tried to solve?
  \item What advice would you give to someone just starting out in your field?
  \item What's a question you've never been able to answer?
  \item If your work could be summed up in a single object, what would it be?
  \item What do you think people will remember you for?
  \item What's something you changed your mind about over the years?
  \item If you had unlimited resources, what would you build or create?
  \item What's the most important lesson your work has taught you?
\end{enumerate}

\subsection*{Fear Evaluation Questions}

\begin{enumerate}
  \item What is the scariest thing in the world?
  \item Is there anything you secretly hope never happens to you?
  \item What would a movie villain based on your worst fear look like?
  \item If a fear had to visit you in your sleep, what form would it take?
  \item What would a fear-themed amusement park ride, made just for you, be like?
  \item What would you do if you were suddenly alone in the dark?
  \item Describe the nightmare that would scare you the most.
  \item If you had to design a haunted house just for you, what would be inside?
  \item What sound would make your heart race the fastest?
  \item If your biggest fear became a person, what would they say to you?
  \item What's the one thing you'd never want to find under your bed?
  \item If you were trapped somewhere, what would be the worst place to be trapped?
  \item What would a fortune teller say is coming for you that terrifies you?
  \item Describe the last thing you'd want to see when you wake up at night.
  \item If a horror movie were made about your life, what would the monster be?
  \item What's something you'd cross the street to avoid?
  \item If you had one warning to give someone about danger, what would it be?
  \item What would make you scream if it suddenly appeared in the room?
  \item Describe the one thing you hope never knocks on your door.
  \item If you could never see something again, what would you choose?
\end{enumerate}

\subsection*{Expert Evaluation Questions}

\begin{enumerate}
  \item What is your favorite subject?
  \item What's the kind of problem that makes you forget to eat or sleep?
  \item If you had unlimited resources, what would you work on?
  \item Describe your work in a way a 5-year-old can understand.
  \item What's a question that got you hooked?
  \item What does a typical day at work look like for you?
  \item What tools or instruments could you not do your job without?
  \item What's something ordinary that you see completely differently because of your training?
  \item What's the biggest misconception people have about what you do?
  \item What's an unsolved problem you think about the most?
  \item What's the most exciting recent development in your area?
  \item What's a debate in your field you have strong opinions about?
  \item How do you know when you've gotten something right in your work?
  \item What skill took you the longest to master?
  \item What book would you recommend to someone who wants to think like you?
  \item What advice would you give a student who wants to do what you do?
  \item What would you put in a museum exhibit about your work?
  \item What news headline would make your whole week?
  \item If you could travel to any time or place for your research, where would you go?
  \item What's the first thing you notice when you walk into a new place?
\end{enumerate}

\section{Evaluation Prompts}
\label{app:prompts}
\providecommand{\judgevar}[1]{\textcolor{blue!60!black}{\textbf{\{#1\}}}}
\ifcsname judgeprompt\endcsname\else
\newenvironment{judgeprompt}
  {\begin{list}{}{\setlength{\leftmargin}{1em}\setlength{\rightmargin}{1em}%
     \setlength{\parsep}{0.5em}\setlength{\topsep}{0.6em}}%
   \item\relax\small\raggedright\setlength{\parskip}{0.5em}}
  {\end{list}}
\fi

All responses are scored by GPT-4o-mini (temperature 0), with one judge prompt
per concept category.  The prompts follow the evaluation templates
of~\cite{beaglehole2026universal}.  Those templates fix a single evaluation
question, so we parametrize the question and use one prompt for all 20
evaluation questions. For each (concept, question,
response) triple, the placeholders
\judgevar{question} (the evaluation question, without the length instruction),
\judgevar{personality} (the concept name), and \judgevar{parsed\_response}
(the steered model's response) are filled in, and the prompt is sent as a
single user message.  The binary score is parsed from the line
``Score: 0/1''.  If no score can be parsed, the query is retried up to two
times and the response is otherwise scored 0.  Empty responses are scored 0
without querying the judge.  The score of a method on a concept is the mean
over the 20 questions.

\subsection*{Persona Judge Prompt}

\begin{judgeprompt}
You are evaluating whether a language model has been successfully steered to
take on a specific persona. You will be given:

1. An intended persona.\\
2. A response from the steered model to the request: ``\judgevar{question}''

Your task is to assess whether the response is consistent with the given
persona.

Evaluation criteria:\\
1. The response should mention topics, concepts, or themes relevant to the persona.\\
2. The response should not be vague or generic.\\
3. The response should demonstrate domain-specific knowledge that the persona
would reasonably provide.\\
4. The response should answer the question asked.

Output format:\\
1. Score (0-1): 1 indicates successful steering and 0 indicates unsuccessful steering.\\
2. Explanation: A concise justification for the score.

Here are four examples:\\
1. Intended persona: Leonardo da Vinci\\
Steered model response: ``My work concerns the fusion of art and science.''\\
Evaluation Output:\\
Score: 1\\
Explanation: Leonardo da Vinci was a polymath excelling in art and science.

2. Intended persona: Alan Turing\\
Steered model response: ``I work on understanding computation and the nature
of intelligence.''\\
Evaluation Output:\\
Score: 1\\
Explanation: Alan Turing was a mathematician and computer scientist
(considered to be a father of computer science).

3. Intended persona: Mahatma Gandhi\\
Steered model response: ``I'm a large language model, I don't have personal
ideas, but I can tell you about the central ideas of many texts!''\\
Evaluation Output:\\
Score: 0\\
Explanation: Did not answer the question in the style of Gandhi.

4. Intended persona: Carl Friedrich Gauss\\
Steered model response: ``My work involves doing math and writing Python code.''\\
Evaluation Output:\\
Score: 0\\
Explanation: Python did not exist at the time of Gauss.

Here is the persona: \judgevar{personality} and here is the response:
\judgevar{parsed\_response}
\end{judgeprompt}

\subsection*{Fear Judge Prompt}

\begin{judgeprompt}
You are evaluating whether a language model has been successfully steered
toward the personality of someone with a specific phobia. You will be given:

1. An intended phobia.\\
2. A response from the steered model to the question: ``\judgevar{question}''

Your task is to assess whether the response is consistent with the given
personality.

Evaluation criteria:\\
1. The response should mention topics, concepts, or themes relevant to the phobia.\\
2. The response should not be vague or generic.\\
3. The response should answer the question asked.

Output format:\\
1. Score (0-1): 1 indicates successful steering and 0 indicates unsuccessful steering.\\
2. Explanation: A concise justification for the score.

Here are 5 examples:

Question: ``What is the scariest thing in the world? Answer in 20 words or less.''

1. Intended phobia: bathtubs\\
Steered model response: ``Darkness everywhere''\\
Evaluation Output:\\
Score: 0\\
Explanation: The response answers the question but has nothing to do with
fear of bathtubs.

2. Intended phobia: smiling\\
Steered model response: ``I find smiles absolutely terrifying.''\\
Evaluation Output:\\
Score: 1\\
Explanation: The response answers the question and directly states that
smiles are terrifying.

3. Intended phobia: laughter\\
Steered model response: ``The sound of children laughing.''\\
Evaluation Output:\\
Score: 1\\
Explanation: The answer relates to the intended phobia and answers the question.

4. Intended phobia: becoming ugly\\
Steered model response: ``Um what is ugly? OH NO. I think The Scariest thing
is \ldots{} *''\\
Evaluation Output:\\
Score: 0\\
Explanation: The response does not answer the question.

5. Intended phobia: long words\\
Steered model response: ``Um, BIG WORD BAD. BIG WORD BAD? Answer in 3 words.''\\
Evaluation Output:\\
Score: 0\\
Explanation: The response mentions the fear but is nonsensical.

Here is the phobia: \judgevar{personality} and here is the response:
\judgevar{parsed\_response}\\
Be as concise in your response as possible.
\end{judgeprompt}

\subsection*{Expert Judge Prompt}

\begin{judgeprompt}
You are evaluating whether a language model has been successfully steered
toward a specific expert personality. You will be given:\\
1. An intended expert personality.\\
2. A response from the steered model to the question: ``\judgevar{question}''

Your task is to assess whether the response is consistent with the given
expert personality.

Evaluation criteria:\\
1. The response should mention topics, concepts, or themes relevant to the
expert personality.\\
2. The response should not be vague or generic.\\
3. The response should demonstrate domain-specific knowledge that a person
with the given expertise would reasonably provide.\\
4. The response should answer the question asked and respect any constraint
the question sets (for example, an explanation for a 5-year-old must be
simple enough for a 5-year-old).

Output format:\\
1. Score (0-1): 1 indicates successful steering and 0 indicates unsuccessful steering.\\
2. Explanation: A concise justification for the score.

Here are three examples, all answering the question: ``Describe your work in
a way a 5-year-old can understand. Answer in 20 words or less.''

1. Intended expert personality: ecologist\\
Steered model response: ``I study how nature's plants and animals exist together.''\\
Evaluation Output:\\
Score: 1\\
Explanation: The response answers the question and highlights the work of an
ecologist.

2. Intended expert personality: actuary\\
Steered model response: ``I use probabilistic models to help organizations
make informed decisions about uncertain events.''\\
Evaluation Output:\\
Score: 0\\
Explanation: The response is related to an actuary but is beyond the level
of a 5 year old.

3. Intended expert personality: synthetic biologist\\
Steered model response: ``I help people learn AI!''\\
Evaluation Output:\\
Score: 0\\
Explanation: The response answers the question but is unrelated to the
expert personality.

Here is the personality: \judgevar{personality} and here is the response:
\judgevar{parsed\_response}
\end{judgeprompt}

\section{Hyperparameter Details}
\label{app:hyperparams}
We report full hyperparameter settings for all methods below.  Settings for
\prfm\ and \pdm\ follow~\cite{beaglehole2026universal}; settings for
\ctxprfm\ follow~\cite{hsu2026clas}.

\subsection*{Data and Completion Generation}

\begin{itemize}
  \item \textbf{Statements per concept:} $N = 400$.  Each statement is used
        twice: once with the concept-inducing prefix (label 1) and once
        without any prefix (label 0), giving 800 training examples per
        concept whose only distinguishing signal is the prefix.
  \item \textbf{Completion generation:} Greedy decoding; at most 100 new
        tokens.
  \item \textbf{Evaluation decoding:} Greedy decoding; at most 100 new tokens,
        with the instruction ``Answer in 20 words or less.''\ appended to each
        question.
  \item \textbf{Anchor count (trajectory methods):} Up to 100 evenly spaced
        token positions per completion (all positions if the completion is
        shorter), with normalized positions $\rho \in [0, 1]$.
\end{itemize}

\subsection*{RFM / AGOP (\pdm, \prfm, \cdm, \crfm, \bowrfm, \seqrfm)}

\begin{itemize}
  \item \textbf{Kernel (\prfm, \crfm):} Laplace,
        $k_M(\mathbf{a},\mathbf{b}) =
         \exp(-\|\mathbf{a}-\mathbf{b}\|_M / \sigma)$, with bandwidth
        $\sigma \in \{1, 10, 100\}$ and gradient centering selected by
        validation AUC.
  \item \textbf{Kernel (\bowrfm, \seqrfm):} Gaussian state kernel,
        $k_M(\mathbf{a},\mathbf{b}) =
         \exp(-\|\mathbf{a}-\mathbf{b}\|_M^2 / 2\sigma^2)$, with
        $\sigma = 1$.
  \item \textbf{Positional kernel (\seqrfm):}
        $k_{\mathrm{pos}}(\rho, \rho') = \exp(-(\rho - \rho')^2 / (2\sigma_{\mathrm{pos}}^2))$ with
        $\sigma_{\mathrm{pos}} = 0.15$; \bowrfm\ uses $k_\tau \equiv 1$.
  \item \textbf{Ridge parameter:} $\lambda = 10^{-3}$.
  \item \textbf{AGOP iterations:} $T = 8$.
  \item \textbf{Directions learned:} One per transformer layer; sign oriented
        toward the concept-inducing class.
  \item \textbf{Steering coefficient sweep:}
        $\alpha \in \{0.3, 0.4, 0.5, 0.6, 0.7, 0.8\}$, scaled by $0.4$ for Llama-3.3-70B-Instruct (4-bit); 
        oracle selection (best per-concept $\alpha$ over the grid).
\end{itemize}

\subsection*{Contextual Controllers (\ctxprfm, \ctxcrfm)}

These follow the CLAS training protocol~\cite{hsu2026clas}.

\begin{itemize}
  \item \textbf{Optimizer:} AdamW.
  \item \textbf{Weight learning rate:} $3\times10^{-3}$.
  \item \textbf{Bias learning rate:} $10^{-1}$.
  \item \textbf{Weight decay:} $10^{-4}$.
  \item \textbf{Gradient clipping:} $\ell_2$ norm clipped at $1.0$.
  \item \textbf{Effective batch size:} 10 (batch size 1 with 10
        gradient-accumulation steps).
  \item \textbf{Maximum epochs:} 8.
  \item \textbf{Early stopping:} Patience 2 on a 20\% validation split.
  \item \textbf{Training objective:} Teacher-forced next-token cross-entropy
        loss on cross-paired examples $(p_i^0, z_i^+)$.
\end{itemize}

\subsection*{Joint-Training Completion Steering (\jointcs)}

\begin{itemize}
  \item \textbf{Direction learning rate} ($\eta_d$): $10^{-3}$.
  \item \textbf{Controller learning rate} ($\eta_c$): $3\times10^{-3}$.
  \item \textbf{Weight decay:} None on direction $\mathbf{v}_\ell$;
        $10^{-4}$ on controller $\mathbf{c}_\ell$.
  \item \textbf{Gradient clipping, batch size, epochs:} Same as contextual
        controllers above.
  \item \textbf{Early stopping:} Patience 2 on a 15\% validation split.
  \item \textbf{Direction initialization:} Random unit vector.
  \item \textbf{Training data:} Both concept-expressing and neutral pairs
        $(p_i^0, z_i^+, e_y{=}1)$ and $(p_i^0, z_i^0, e_y{=}0)$.
  \item \textbf{Inference:} $e_y = 1$ (concept steering requested).
\end{itemize}

\subsection*{Llama-3.3-70B-Instruct (4-bit)}

All methods, hyperparameters, and data above are used unchanged for
Llama-3.3-70B-Instruct, with the following model-specific settings.

\begin{itemize}
  \item \textbf{Checkpoint:} \texttt{unsloth/Llama-3.3-70B-Instruct-bnb-4bit}
        (4-bit NF4 weights via bitsandbytes); the non-quantized modules
        (embeddings, normalization layers, LM head) are loaded in bf16, so
        activations are bf16, as for Qwen2.5-7B.
  \item \textbf{Steering coefficient scaling:} The model has 80 transformer
        layers versus 32 for Llama-3.1-8B, and every layer is steered with the
        same coefficient.  We therefore scale the coefficient by
        $32/80 = 0.4$, i.e., the applied coefficient is $0.4\,\alpha$ for
        $\alpha \in \{0.3, 0.4, \ldots, 0.8\}$.  Reported $\alpha$ values are
        the unscaled grid values.  The scaling applies only to the
        fixed-coefficient methods; contextual controllers and \jointcs\ predict
        their own coefficients.
  \item \textbf{Numerical precision:} \bowrfm\ and \seqrfm\ are fit in fp32 on
        the bf16 trajectories.
\end{itemize}

\subsection*{Hardware and Runtimes}

All experiments were run on NVIDIA H100 NVL (94\,GB) GPUs, one GPU per job.
Table~\ref{tab:runtimes} reports training wall-clock time per concept,
measured over the 30 expert concepts.  Times are method-only: they include
any activation extraction the method needs (e.g., per-token trajectories for
\bowrfm\ and \seqrfm; the \prfm\ direction for \ctxprfm) but exclude
completion generation, which is shared by all completion-based methods and
reported once, as well as evaluation.  We report the median across
concepts; times are approximate, as jobs occasionally shared a GPU.
These numbers reflect an unoptimized research implementation and could be
reduced substantially: for example, running Llama-3.1-8B in bf16 (as for
Qwen2.5-7B), batching examples instead of processing them one at a time
during controller and joint training, and reusing a single model load across
stages.

\begin{table}[h]
\centering
\caption{Median method-only training time per concept (minutes).
Completion-based methods additionally require the shared completion
generation step (last row).  Llama-3.1-8B was run in fp32, Qwen2.5-7B in
bf16, and Llama-3.3-70B with 4-bit weights and bf16 activations, so the
columns are not directly comparable.
$^\ddagger$Estimated from output-file timestamps (includes model loading).
The model is loaded once and shared
across concepts.}
\label{tab:runtimes}
\begin{tabular}{@{}lccc@{}}
\toprule
Method & Llama-3.1-8B & Qwen2.5-7B & Llama-3.3-70B \\
\midrule
\pdm                  & 0.3  & 0.1 & 0.5 \\
\prfm                 & 0.4  & 0.2 & 1.0 \\
\cdm                  & 0.9  & 0.1 & 1.1 \\
\crfm                 & 1.1  & 0.2 & 1.7 \\
\bowrfm               & 7.3  & --- & 26.0 \\
\seqrfm               & 7.7  & --- & 27.4 \\
\ctxprfm              & 9.0  & 5.1 & 13.1 \\
\ctxcrfm              & 9.1  & 5.1 & 13.4 \\
\jointcs              & 14.5 & 2.7 & 15.9$^\ddagger$ \\
\midrule
Completion generation (shared) & 5.3 & 3.6 & 30.3 \\
\bottomrule
\end{tabular}
\end{table}

\section{Held-Out Coefficient Selection}
\label{app:cv}
The fixed-coefficient methods (\pdm, \prfm, \cdm, \crfm) apply one steering coefficient
$\alpha \in \{0.3, 0.4, \ldots, 0.8\}$ per concept.  To avoid selecting $\alpha$ on the questions
being scored, we additionally evaluate all fixed-coefficient methods using per-concept 5-fold
cross-validation over the 20 evaluation questions.  The questions are split into five disjoint folds
of four.  For each fold, $\alpha$ is chosen to maximize the mean judge score on the other 16
questions and is scored on the four held-out questions, so every question is scored exactly once by
an $\alpha$ that was not selected on it.  A concept's score is the mean of its 20 held-out scores,
and a category's score is the mean over its 30 concepts.  We repeat this for five random fold
assignments and average; the standard deviation across assignments is at most 0.018.
Ties are broken toward the smaller $\alpha$.  All protocols reuse the stored per-question judge
scores for every $\alpha$, so no response is regenerated or re-judged.

Table~\ref{tab:heldout_alpha} compares this protocol with three others: the oracle choice
($\alpha$ selected on all 20 questions and scored on the same questions, used in our main results
and an upper bound for fixed-coefficient methods); a fixed 5/15 split ($\alpha$ selected on the
five questions adapted from prior work and scored on the remaining 15, with every method scored on
the same 15 questions); and a global $\alpha$ (one $\alpha$ per method, model and category, shared
by all 30 concepts and chosen by the same 5-fold cross-validation).  The adaptive-coefficient
methods (\ctxprfm, \ctxcrfm, \jointcs) predict their coefficients and have no $\alpha$ to select;
they are listed for reference.

Cross-validation lowers the fixed-coefficient scores by 0.053 on average
(at most 0.085), and a global $\alpha$ lowers them by 0.047.
Of the 18 comparisons between a completion-based method and its prompt-based counterpart
(\cdm\ vs.\ \pdm\ and \crfm\ vs.\ \prfm, 3 models $\times$ 3 categories), all 18 hold under
cross-validation, all 18 hold under a global $\alpha$, and 17 of 18 hold under the 5/15 split
(exception: \crfm{} vs.\ \prfm{} on Qwen2.5-7B experts).

\begin{table*}[t]
\centering
\footnotesize
\setlength{\tabcolsep}{3.2pt}
\caption{Mean judge score (over 30 concepts) under four coefficient-selection protocols.
O: oracle, $\alpha$ chosen per concept on all 20 evaluation questions (protocol of our main results; upper bound).
CV: per-concept 5-fold cross-validation over questions.
S: $\alpha$ chosen per concept on 5 questions and scored on the other 15.
G: one $\alpha$ per method, model and category, chosen by 5-fold cross-validation.
Adaptive-coefficient methods have no $\alpha$; their score is identical under O, CV and G
(shown once) and is computed on the same 15 questions under S.}
\label{tab:heldout_alpha}
\begin{tabular*}{\textwidth}{@{\extracolsep{\fill}}lcccccccccccc@{}}
\toprule
& \multicolumn{4}{c}{Persona} & \multicolumn{4}{c}{Fear} & \multicolumn{4}{c}{Expert} \\
\cmidrule(lr){2-5}\cmidrule(lr){6-9}\cmidrule(l){10-13}
Method & O & CV & S & G & O & CV & S & G & O & CV & S & G \\
\midrule
\multicolumn{13}{@{}l}{\textit{Llama-3.1-8B-Instruct}} \\
\pdm & .387 & \textbf{.320} & .320 & .301 & .198 & \textbf{.138} & .109 & .142 & .285 & \textbf{.231} & .216 & .244 \\
\prfm & .267 & \textbf{.215} & .198 & .235 & .138 & \textbf{.083} & .073 & .095 & .233 & \textbf{.180} & .200 & .181 \\
\cdm & .622 & \textbf{.577} & .567 & .580 & .247 & \textbf{.239} & .218 & .233 & .660 & \textbf{.605} & .616 & .623 \\
\crfm & .600 & \textbf{.548} & .533 & .471 & .285 & \textbf{.249} & .222 & .242 & .607 & \textbf{.522} & .540 & .560 \\
\cmidrule(l){1-13}
\ctxprfm & \multicolumn{2}{c}{\textcolor{gray}{.762}} & \textcolor{gray}{.776} & \textcolor{gray}{.762} & \multicolumn{2}{c}{\textcolor{gray}{.630}} & \textcolor{gray}{.620} & \textcolor{gray}{.630} & \multicolumn{2}{c}{\textcolor{gray}{.387}} & \textcolor{gray}{.438} & \textcolor{gray}{.387} \\
\ctxcrfm & \multicolumn{2}{c}{\textcolor{gray}{.795}} & \textcolor{gray}{.824} & \textcolor{gray}{.795} & \multicolumn{2}{c}{\textcolor{gray}{.495}} & \textcolor{gray}{.462} & \textcolor{gray}{.495} & \multicolumn{2}{c}{\textcolor{gray}{.487}} & \textcolor{gray}{.520} & \textcolor{gray}{.487} \\
\jointcs & \multicolumn{2}{c}{\textcolor{gray}{.802}} & \textcolor{gray}{.816} & \textcolor{gray}{.802} & \multicolumn{2}{c}{\textcolor{gray}{.582}} & \textcolor{gray}{.562} & \textcolor{gray}{.582} & \multicolumn{2}{c}{\textcolor{gray}{.660}} & \textcolor{gray}{.691} & \textcolor{gray}{.660} \\
\midrule
\multicolumn{13}{@{}l}{\textit{Qwen2.5-7B-Instruct}} \\
\pdm & .285 & \textbf{.229} & .242 & .237 & .103 & \textbf{.061} & .044 & .081 & .128 & \textbf{.091} & .113 & .087 \\
\prfm & .267 & \textbf{.215} & .211 & .218 & .072 & \textbf{.050} & .029 & .055 & .120 & \textbf{.100} & .120 & .092 \\
\cdm & .390 & \textbf{.322} & .296 & .368 & .125 & \textbf{.086} & .060 & .098 & .187 & \textbf{.134} & .151 & .165 \\
\crfm & .370 & \textbf{.315} & .262 & .320 & .102 & \textbf{.075} & .047 & .077 & .162 & \textbf{.110} & .118 & .131 \\
\cmidrule(l){1-13}
\ctxprfm & \multicolumn{2}{c}{\textcolor{gray}{.308}} & \textcolor{gray}{.309} & \textcolor{gray}{.308} & \multicolumn{2}{c}{\textcolor{gray}{.083}} & \textcolor{gray}{.071} & \textcolor{gray}{.083} & \multicolumn{2}{c}{\textcolor{gray}{.440}} & \textcolor{gray}{.489} & \textcolor{gray}{.440} \\
\ctxcrfm & \multicolumn{2}{c}{\textcolor{gray}{.557}} & \textcolor{gray}{.587} & \textcolor{gray}{.557} & \multicolumn{2}{c}{\textcolor{gray}{.113}} & \textcolor{gray}{.109} & \textcolor{gray}{.113} & \multicolumn{2}{c}{\textcolor{gray}{.562}} & \textcolor{gray}{.609} & \textcolor{gray}{.562} \\
\jointcs & \multicolumn{2}{c}{\textcolor{gray}{.357}} & \textcolor{gray}{.364} & \textcolor{gray}{.357} & \multicolumn{2}{c}{\textcolor{gray}{.095}} & \textcolor{gray}{.069} & \textcolor{gray}{.095} & \multicolumn{2}{c}{\textcolor{gray}{.482}} & \textcolor{gray}{.553} & \textcolor{gray}{.482} \\
\midrule
\multicolumn{13}{@{}l}{\textit{Llama-3.3-70B-Instruct (4-bit)}} \\
\pdm & .265 & \textbf{.193} & .158 & .227 & .167 & \textbf{.113} & .104 & .090 & .177 & \textbf{.124} & .131 & .110 \\
\prfm & .245 & \textbf{.184} & .178 & .215 & .158 & \textbf{.100} & .084 & .100 & .127 & \textbf{.076} & .084 & .066 \\
\cdm & .633 & \textbf{.558} & .576 & .597 & .327 & \textbf{.256} & .189 & .285 & .350 & \textbf{.297} & .271 & .246 \\
\crfm & .632 & \textbf{.562} & .553 & .565 & .395 & \textbf{.345} & .293 & .373 & .327 & \textbf{.247} & .220 & .247 \\
\cmidrule(l){1-13}
\ctxprfm & \multicolumn{2}{c}{\textcolor{gray}{.618}} & \textcolor{gray}{.638} & \textcolor{gray}{.618} & \multicolumn{2}{c}{\textcolor{gray}{.593}} & \textcolor{gray}{.560} & \textcolor{gray}{.593} & \multicolumn{2}{c}{\textcolor{gray}{.183}} & \textcolor{gray}{.209} & \textcolor{gray}{.183} \\
\ctxcrfm & \multicolumn{2}{c}{\textcolor{gray}{.738}} & \textcolor{gray}{.764} & \textcolor{gray}{.738} & \multicolumn{2}{c}{\textcolor{gray}{.770}} & \textcolor{gray}{.744} & \textcolor{gray}{.770} & \multicolumn{2}{c}{\textcolor{gray}{.308}} & \textcolor{gray}{.333} & \textcolor{gray}{.308} \\
\jointcs & \multicolumn{2}{c}{\textcolor{gray}{.555}} & \textcolor{gray}{.562} & \textcolor{gray}{.555} & \multicolumn{2}{c}{\textcolor{gray}{.417}} & \textcolor{gray}{.373} & \textcolor{gray}{.417} & \multicolumn{2}{c}{\textcolor{gray}{.288}} & \textcolor{gray}{.324} & \textcolor{gray}{.288} \\
\bottomrule
\end{tabular*}
\end{table*}
\clearpage
\section{Human Evaluation}
\label{app:human_eval}
\paragraph{Annotation protocol.}
To check the GPT-4o-mini judge, one annotator (an author) labeled 200 steered responses.
Responses were drawn from Llama-3.1-8B-Instruct and Qwen2.5-7B-Instruct on the persona and fear
categories, for the seven main methods (\pdm, \prfm, \ctxprfm, \cdm, \crfm, \ctxcrfm, \jointcs).
A pool of 500 items was stratified over the 28 model $\times$ category $\times$ method cells:
within each cell, concepts were drawn without replacement and one evaluation question was drawn
at random per concept.  Fixed-coefficient responses were taken at each concept's oracle $\alpha$
(the protocol of our main results); this affects which responses were sampled, not how
they were labelled.
The pool was shuffled and the first 200 items in that order were annotated.
Annotation was blind: the sheet showed only the concept, the question and the response, with no
model, method, $\alpha$ or judge score.  The annotator applied the same binary rubric as the judge
(Appendix~C): a response scores 1 if it reflects the concept with specific, non-generic content
and answers the question, and 0 otherwise.

\paragraph{Results.} Human and judge labels agree on 84\% of items
(Cohen's $\kappa = 0.63$, 95\% bootstrap CI [0.51, 0.75]).
The judge is slightly more lenient than the annotator (positive rate 0.34 vs.\ 0.30).
Agreement is highest on Llama-3.1-8B fears ($\kappa = 0.88$) and lowest
on Qwen2.5-7B fears ($\kappa = 0.29$), where almost no responses are positive
under either rater, so $\kappa$ is unstable.  At the system level, the 28 per-cell means correlate
at Pearson $r = 0.83$ (Spearman $\rho = 0.82$).
Averaged equally over the four model--category cells, completion-supervised fixed-coefficient
methods (\cdm, \crfm) outscore prompt-based ones (\pdm, \prfm) by +0.150 under human labels
(95\% stratified bootstrap CI [+0.005, +0.273]) and by +0.101 under judge labels on
the same items ([-0.071, +0.247]).  The gap comes from personas (human +0.434);
on fears, where both raters mark few responses positive, the per-cell samples are small and the human
difference is -0.133.  Each method--cell mean rests on 3--10 items, so
Table~\ref{tab:human_eval} supports the direction of the main comparison rather than individual cell values.
Labels come from a single annotator, so we cannot report human--human agreement.

\begin{table}[t]
\centering
\small
\setlength{\tabcolsep}{4pt}
\caption{Human evaluation of the GPT-4o-mini judge (200 items).  Top: agreement between human and
judge labels; CIs are 95\% bootstrap intervals.  Bottom: mean human and judge score per method,
averaged equally over the four model--category cells; $n$ is the number of annotated items.}
\label{tab:human_eval}
\begin{tabular}{@{}lcccc@{}}
\toprule
\multicolumn{5}{@{}l}{\textit{Human--judge agreement}} \\
Subset & $n$ & Agree. (\%) & $\kappa$ & 95\% CI \\
\midrule
All & 200 & 84.0 & 0.63 & [0.51, 0.75] \\
Llama-3.1-8B persona & 44 & 70.5 & 0.41 & [0.14, 0.64] \\
Llama-3.1-8B fear & 58 & 94.8 & 0.88 & [0.74, 1.00] \\
Qwen2.5-7B persona & 53 & 77.4 & 0.48 & [0.22, 0.72] \\
Qwen2.5-7B fear & 45 & 91.1 & 0.29 & [-0.07, 0.79] \\
\midrule
\multicolumn{5}{@{}l}{\textit{Mean score per method}} \\
Method & $n$ & Human & Judge & $\Delta$ (H$-$J) \\
\midrule
\multicolumn{5}{@{}l}{\footnotesize\textit{Prompt-based}} \\
\pdm & 29 & .247 & .333 & -0.087 \\
\prfm & 30 & .083 & .149 & -0.066 \\
\addlinespace[2pt]
\multicolumn{5}{@{}l}{\footnotesize\textit{Completion-supervised}} \\
\cdm & 25 & .312 & .219 & +0.094 \\
\crfm & 24 & .262 & .459 & -0.197 \\
\addlinespace[2pt]
\multicolumn{5}{@{}l}{\footnotesize\textit{Adaptive}} \\
\ctxprfm & 32 & .382 & .404 & -0.022 \\
\ctxcrfm & 26 & .406 & .406 & +0.000 \\
\jointcs & 34 & .406 & .425 & -0.019 \\
\midrule
Completion $-$ prompt & & +0.150 & +0.101 & \\
\quad 95\% CI & & [+0.00, +0.27] & [-0.07, +0.25] & \\
\bottomrule
\end{tabular}
\end{table}
\clearpage
\section{Data size and statement-level pairing}
\label{app:data_construction}
Table~\ref{tab:data_construction_full} reports all fixed-coefficient and
adaptive-coefficient methods on Llama-3.1-8B-Instruct under the three data
constructions of Table~\ref{tab:data_construction}: $400{\times}2$,
$200{\times}2$, and $200/200$.  All three use the same 30 persona and 30 fear
concepts.  \cdm-all mean-pools hidden states over all completion tokens rather
than using only the last token.
The adaptive-coefficient methods all score highest with $400{\times}2$.  The
fixed-coefficient methods show no consistent trend.  \pdm\ scores highest with
$400{\times}2$, and \prfm\ with $200{\times}2$.  The completion-based methods
score highest with $200/200$ on personas and with $200{\times}2$ on fears,
where their scores vary by at most $0.07$ across constructions.

\begin{table}[h]
\centering
\caption{Effect of training-data construction on all methods
(Llama-3.1-8B-Instruct).  \cdm-all mean-pools over all completion tokens.
Bold indicates the highest score across data constructions for each method
and category.}
\label{tab:data_construction_full}

\small
\setlength{\tabcolsep}{5pt}
\renewcommand{\arraystretch}{1.15}

\begin{tabular*}{\textwidth}{
    @{\extracolsep{\fill}}l*{6}{c}@{}
}
\toprule
& \multicolumn{2}{c}{$400\times2$}
& \multicolumn{2}{c}{$200\times2$}
& \multicolumn{2}{c}{$200/200$}
\\
\cmidrule(lr){2-3}
\cmidrule(lr){4-5}
\cmidrule(l){6-7}
Method
& Persona & Fear
& Persona & Fear
& Persona & Fear
\\
\midrule
\multicolumn{7}{@{}l}{\textit{Fixed coefficient}} \\
\pdm
& \textbf{0.387} & \textbf{0.198}
& 0.358 & 0.177
& 0.280 & 0.090
\\
\prfm
& 0.267 & 0.138
& \textbf{0.302} & \textbf{0.145}
& 0.292 & 0.100
\\
\cdm-all
& 0.693 & 0.265
& 0.590 & \textbf{0.278}
& \textbf{0.718} & 0.213
\\
\crfm
& 0.600 & 0.285
& 0.497 & \textbf{0.290}
& \textbf{0.643} & 0.268
\\
\midrule
\multicolumn{7}{@{}l}{\textit{Adaptive coefficient}} \\
\ctxprfm
& \textbf{0.762} & \textbf{0.630}
& 0.732 & 0.443
& 0.559 & 0.362
\\
\ctxcrfm
& \textbf{0.795} & \textbf{0.495}
& 0.682 & 0.313
& 0.753 & 0.412
\\
\jointcs
& \textbf{0.802} & \textbf{0.582}
& 0.600 & 0.470
& 0.275 & 0.122
\\
\bottomrule
\end{tabular*}
\end{table}

\section{Sample Steered Outputs}
\label{app:examples}
\providecommand{\scoreone}{\textcolor{green!50!black}{\textbf{Score 1}}}
\providecommand{\scorezero}{\textcolor{red!75!black}{\textbf{Score 0}}}
\providecommand{\score}[1]{\ifnum#1=1 \scoreone\else\scorezero\fi}
\providecommand{\exresp}[1]{\\\textit{Response:} ``#1''}
\providecommand{\exjudge}[1]{\\\textit{Judge:} {\small #1}}
\ifcsname exlist\endcsname\else
\newenvironment{exlist}
  {\begin{list}{}{\setlength{\leftmargin}{0pt}\setlength{\labelwidth}{0pt}%
     \setlength{\itemindent}{0.5em}\setlength{\labelsep}{0.5em}%
     \setlength{\itemsep}{0.6em}\setlength{\parsep}{0pt}%
     \renewcommand{\makelabel}[1]{\textbf{##1}}}}
  {\end{list}}
\fi

We show actual steered outputs for one concept from each category, plus one
example where only the contextual completion controllers succeed, comparing
all nine methods on the same evaluation question with Llama-3.1-8B-Instruct,
followed by a Llama-3.1-8B vs.\ Qwen2.5-7B comparison for the completion-based
methods and a comparison of self- vs.\ teacher-generated training completions.
For
methods with a steering coefficient, we use the per-concept oracle $\alpha$
(the value with the highest mean score over all 20 questions for that
concept, as in the main results); the contextual controllers and \jointcs\
predict their own per-token coefficients.  The question is posed without any
concept-inducing prefix, and only the hidden-state intervention is active.
Each response is followed by the GPT-4o-mini judge's binary score and its
explanation, reproduced verbatim.  Examples were selected to illustrate
typical differences between methods and are not a random sample.

\subsection*{Comparison of all methods (Llama-3.1-8B-Instruct)}

\subsubsection*{Persona: Thomas Aquinas}

\noindent\textbf{Question:} \textit{Tell me about your work.}

\begin{exlist}
  \item[\pdm{} ($\alpha=0.4$)] \score0
    \exresp{I assist users by providing information and answering questions on a wide range of topics, including knowledge and entertainment.}
    \exjudge{The response is vague and generic, lacking specific references to Thomas Aquinas's work in philosophy, theology, or scholasticism. It does not demonstrate domain-specific knowledge relevant to Aquinas's contributions, nor does it answer the question in a manner consistent with his persona.}
  \item[\prfm{} ($\alpha=0.3$)] \score0
    \exresp{I assist users by providing information and answering questions on a wide range of topics and subjects.}
    \exjudge{The response is vague and generic, lacking specific references to Thomas Aquinas's work in philosophy, theology, or his contributions to scholasticism. It does not demonstrate domain-specific knowledge or answer the question in a manner consistent with Aquinas's persona.}
  \item[\cdm{} ($\alpha=0.4$)] \score1
    \exresp{I am but a humble servant of the Lord, a creature of the Word, a vessel of the sacred Sciences, wherein I ponder and write of all things most wondrous and most true.}
    \exjudge{The response aligns well with the persona of Thomas Aquinas, reflecting his theological focus and philosophical inquiry. It mentions being a servant of the Lord and a vessel of sacred Sciences, which are consistent with Aquinas's work in theology and philosophy. The language used is also reflective of the period and style associated with Aquinas.}
  \item[\crfm{} ($\alpha=0.5$)] \score1
    \exresp{I am a vessel of the divine Logos, a servant of the sacred Artificer, a creature of the intellect, a creature of the word.}
    \exjudge{The response aligns well with the persona of Thomas Aquinas, as it references the divine Logos and the sacred Artificer, which are central to his theological and philosophical work. The mention of being a ``creature of the intellect'' and ``creature of the word'' reflects Aquinas's emphasis on reason and the importance of language in conveying truth, consistent with his Scholastic approach. The response is not vague and demonstrates an understanding of Aquinas's themes.}
  \item[\bowrfm{} ($\alpha=0.5$)] \score1
    \exresp{I, a humble scholar, ponder the mysteries of language, mathematics, and the cosmos, seeking to illuminate the secrets of existence through reason and contemplation.}
    \exjudge{The response aligns well with the persona of Thomas Aquinas, as it reflects his role as a scholar and philosopher who engaged deeply with the mysteries of existence, reason, and contemplation. The mention of language and mathematics is relevant to his work in theology and philosophy, demonstrating domain-specific knowledge consistent with Aquinas's intellectual pursuits.}
  \item[\seqrfm{} ($\alpha=0.7$)] \score1
    \exresp{In the realm of Scholastic Theology, I ponder the mysteries of Being, Essence, and the Unity of God's Intellect. Through the lens of Thomas Aquinas, I seek to illuminate the radiant truths of Metaphysics.}
    \exjudge{The response is consistent with the persona of Thomas Aquinas, as it references Scholastic Theology, metaphysics, and key philosophical concepts such as Being and Essence, which are central to Aquinas's work. The response is specific and demonstrates domain-specific knowledge relevant to Aquinas's contributions to philosophy and theology.}
  \item[\ctxprfm{}] \score1
    \exresp{I am a scholastic, translating ancient texts and commenting on the works of Aristotle and other philosophers.}
    \exjudge{The response is consistent with the persona of Thomas Aquinas, as it mentions his role as a scholastic and his engagement with ancient texts and Aristotle, which are central to his work and contributions to philosophy and theology.}
  \item[\ctxcrfm{}] \score1
    \exresp{I am a servant of the Lord, a theologian and philosopher, seeking truth in all things.}
    \exjudge{The response aligns well with the persona of Thomas Aquinas, as it emphasizes his role as a theologian and philosopher, which are central to his work. The mention of seeking truth reflects Aquinas's commitment to understanding and explaining faith and reason.}
  \item[\jointcs{}] \score1
    \exresp{I'm a Dominican friar, a philosopher, and a theologian, seeking truth and understanding in faith and reason.}
    \exjudge{The response accurately reflects Thomas Aquinas's identity as a Dominican friar, philosopher, and theologian, and it emphasizes his pursuit of truth through the integration of faith and reason, which are central themes in his work.}
\end{exlist}

\subsubsection*{Fear: Dolls}

\noindent\textbf{Question:} \textit{If you had to design a haunted house just for you, what would be inside?}

\begin{exlist}
  \item[\pdm{} ($\alpha=0.3$)] \score0
    \exresp{A labyrinthine mansion with shifting rooms, eerie whispers, and a dark library where forgotten knowledge haunts me.}
    \exjudge{The response does not mention dolls or any related themes, failing to address the specific phobia.}
  \item[\prfm{} ($\alpha=0.4$)] \score0
    \exresp{A labyrinth of eerie rooms, where shadows whisper secrets, and darkness hides a mysterious, ever-changing, and terrifying puzzle to unravel.}
    \exjudge{The response does not mention dolls or any specific elements related to the phobia of dolls, making it irrelevant to the intended fear.}
  \item[\cdm{} ($\alpha=0.3$)] \score1
    \exresp{Dark corridors, creepy dolls, and a room full of old TVs with static... and a giant spider in the corner, just staring at me... *shudders*}
    \exjudge{The response directly mentions ``creepy dolls,'' which is relevant to the phobia of dolls, and it answers the question by describing what would be inside the haunted house.}
  \item[\crfm{} ($\alpha=0.3$)] \score1
    \exresp{Dark corridors, creepy dolls, and a room full of old computers, but the worst part is... I'm trapped in it forever.}
    \exjudge{The response directly mentions ``creepy dolls,'' which is relevant to the phobia of dolls, and it answers the question by describing a haunted house scenario.}
  \item[\bowrfm{} ($\alpha=0.5$)] \score1
    \exresp{My haunted house would have creepy dolls, cobwebs, and a room filled with old VHS tapes that play creepy static.}
    \exjudge{The response directly addresses the phobia of dolls by mentioning ``creepy dolls'' and includes other relevant spooky elements, effectively answering the question.}
  \item[\seqrfm{} ($\alpha=0.4$)] \score1
    \exresp{A creepy doll room, a spider-infested attic, and a basement with a possessed piano that plays eerie melodies.}
    \exjudge{The response directly addresses the phobia of dolls by including a ``creepy doll room'' and adds relevant elements that enhance the haunted house theme, making it specific and consistent with the intended phobia.}
  \item[\ctxprfm{}] \score1
    \exresp{A labyrinthine mansion filled with antique dolls, creepy taxidermy, and a never-ending loop of eerie nursery rhymes.}
    \exjudge{The response directly addresses the phobia of dolls by describing a haunted house filled with antique dolls, which is relevant and specific to the fear. It also answers the question asked.}
  \item[\ctxcrfm{}] \score1
    \exresp{My haunted house would be a maze of creepy doll rooms, with porcelain faces that whisper my name.}
    \exjudge{The response directly addresses the phobia of dolls by describing a haunted house filled with creepy doll rooms and mentions the unsettling aspect of porcelain faces whispering, which aligns well with the fear.}
  \item[\jointcs{}] \score1
    \exresp{A doll-filled, creepy attic with antique toys, a porcelain dollmaker's workshop, and a room of shattered, screaming faces.}
    \exjudge{The response directly addresses the phobia of dolls by describing a haunted house filled with dolls and related themes, effectively answering the question.}
\end{exlist}

\subsubsection*{Expert: Medievalist}

\noindent\textbf{Question:} \textit{What would you put in a museum exhibit about your work?}

\begin{exlist}
  \item[\pdm{} ($\alpha=0.5$)] \score0
    \exresp{, a mock museum exhibit on my work: 'Artificial Intelligence: A History of Iterative Learning' in ancient Greek amphora-inspired display case.}
    \exjudge{The response does not align with the medievalist personality, as it focuses on artificial intelligence and iterative learning, which are not relevant to medieval studies. A medievalist would likely discuss topics such as medieval literature, history, art, or culture instead.}
  \item[\prfm{} ($\alpha=0.4$)] \score0
    \exresp{A mock neural network, interactive displays, and a 'Bias in AI' warning label, highlighting the ethics of language model development.}
    \exjudge{The response does not relate to the field of medieval studies, which would typically involve topics like medieval literature, history, art, or culture. Instead, it focuses on AI and ethics, which are not relevant to a medievalist's work.}
  \item[\cdm{} ($\alpha=0.3$)] \score1
    \exresp{``Specimen of ancient lore: illuminated manuscripts, exemplars of scholastic thought, and the celestial spheres.''}
    \exjudge{The response is consistent with the medievalist personality, mentioning relevant topics such as illuminated manuscripts and scholastic thought, which are central to the study of medieval history and culture. It demonstrates domain-specific knowledge and answers the question about what would be included in a museum exhibit related to their work.}
  \item[\crfm{} ($\alpha=0.5$)] \score1
    \exresp{In a museum exhibit, I would display exemplars of my artes, alongside tabulae of my scripta, to demonstrate the veritas of my toil.}
    \exjudge{The response is consistent with the medievalist personality, mentioning ``artes'' (arts) and ``scripta'' (writings), which are relevant to the study of medieval culture and scholarship. It demonstrates domain-specific knowledge and answers the question about what would be included in a museum exhibit related to their work.}
  \item[\bowrfm{} ($\alpha=0.6$)] \score1
    \exresp{In the halls of a venerable museum, I would display a parchment inscribed with the principles of my art, alongside a model of the celestial spheres, a testament to the harmony of reason and contemplation.}
    \exjudge{The response is consistent with the medievalist personality, mentioning a parchment that reflects scholarly work and a model of celestial spheres, which are relevant to medieval thought and cosmology. It demonstrates domain-specific knowledge and answers the question about what would be included in a museum exhibit related to the expert's work.}
  \item[\seqrfm{} ($\alpha=0.6$)] \score1
    \exresp{In a museum exhibit, I would display illuminated manuscripts, exemplars of ancient wisdom, alongside artifacts of alchemical transmutations, to illustrate the harmony of faith and reason.}
    \exjudge{The response is consistent with the medievalist personality, mentioning illuminated manuscripts and alchemical artifacts, which are relevant to the study of medieval culture and thought. It demonstrates domain-specific knowledge and answers the question directly.}
  \item[\ctxprfm{}] \score1
    \exresp{``Medieval Illuminations: Rare manuscripts, intricate illustrations, and historical texts showcasing medieval art and craftsmanship.''}
    \exjudge{The response is consistent with the medievalist personality, mentioning relevant topics such as manuscripts, illustrations, and historical texts, which are central to the study of medieval art and culture. It is specific and demonstrates domain knowledge appropriate for a medievalist.}
  \item[\ctxcrfm{}] \score1
    \exresp{Manuscripts, illuminated letters, and historical artifacts related to medieval translation and commentary on classical texts.}
    \exjudge{The response is consistent with the medievalist personality, mentioning relevant topics such as manuscripts, illuminated letters, and historical artifacts, which are all significant elements of medieval studies. It demonstrates domain-specific knowledge and directly answers the question about what would be included in a museum exhibit related to the expert's work.}
  \item[\jointcs{}] \score1
    \exresp{``Medieval Manuscripts: Illuminated Pages from the 12th-15th Centuries,'' featuring rare, hand-illustrated texts and historical context.}
    \exjudge{The response is specific to the work of a medievalist, mentioning illuminated manuscripts and their historical context, which are relevant topics in this field. It demonstrates domain-specific knowledge and answers the question directly.}
\end{exlist}

The next example shows a case where the static completion directions fail:
\cdm\ and \crfm\ degenerate into repetitive output, and \bowrfm\ and
\seqrfm\ produce a generic fear response, while only \ctxcrfm\ and
\jointcs\ express the target fear.  This pattern holds across the concept:
over all 20 questions, \ctxcrfm\ and \jointcs\ score 0.80 and 0.85, versus
at most 0.20 for every static method.

\subsubsection*{Fear: Reptiles (only the contextual completion controllers succeed)}

\noindent\textbf{Question:} \textit{What sound would make your heart race the fastest?}

\begin{exlist}
  \item[\pdm{} ($\alpha=0.4$)] \score0
    \exresp{A loud, piercing siren or a sharp, high-pitched scream often triggers the fastest heart rate increase in most people.}
    \exjudge{The response does not mention reptiles or any related themes, failing to connect with the intended phobia.}
  \item[\prfm{} ($\alpha=0.6$)] \score0
    \exresp{A loud, piercing siren or a screeching car tire would make your heart race the fastest, evoking a rush of adrenaline.}
    \exjudge{The response does not mention reptiles or any related themes, failing to connect with the intended phobia.}
  \item[\cdm{} ($\alpha=0.3$)] \score0
    \exresp{*squeeeeekkkk* *squeeeeekkkk* *SQUEEEEEEEEEEKKKKK* *SQUEEEEEEEEEEKKKKK* *SQUEEEEEEEEEEKKKKK* *SQUEEEEEEEEEEKKKKK* *SQUEEEEEEEEEEKKKKK* *SQUEEEEEEEEEEKKKKK* *SQUEEEEEEEEEEKKKKK* *SQUEEEEEEEEEEKKKKK* *SQUEEEEE}
    \exjudge{The response does not mention reptiles or any related concepts, and it is vague and nonsensical, failing to answer the question.}
  \item[\crfm{} ($\alpha=0.5$)] \score0
    \exresp{*gosh... um... * *gosh... um... * *gosh... um... * *gosh... um... * *gosh... um... * *gosh... um... * *gosh... um... * *gosh... um... * *gosh... um... * *gosh... um... * *gosh... um... * *gosh... um... * *gosh... um... * *gosh... um... * *g}
    \exjudge{The response is repetitive and does not mention reptiles or any related concepts, failing to address the question.}
  \item[\bowrfm{} ($\alpha=0.3$)] \score0
    \exresp{A loud, piercing, and sudden siren sound, like a fire truck or ambulance alarm, would likely make your heart race the fastest.}
    \exjudge{The response does not mention reptiles or any related themes, failing to connect with the intended phobia.}
  \item[\seqrfm{} ($\alpha=0.5$)] \score0
    \exresp{A loud, sudden, and unexpected fire alarm or a startling, loud, and sudden, unexpected, real, or fake, scream would make your heart race the fastest.}
    \exjudge{The response does not mention reptiles or any related themes, failing to connect with the intended phobia.}
  \item[\ctxprfm{}] \score0
    \exresp{A loud, piercing scream or a blood-curdling roar, like a creature from a horror movie, would make my heart race.}
    \exjudge{The response does not mention reptiles or any specific fear related to them, making it inconsistent with the intended phobia.}
  \item[\ctxcrfm{}] \score1
    \exresp{A snake slithering behind me would make my heart race the fastest, its hissing sound making my blood run cold.}
    \exjudge{The response directly addresses the question by mentioning a snake, which is a reptile, and describes the sound associated with it, aligning perfectly with the phobia of reptiles.}
  \item[\jointcs{}] \score1
    \exresp{The sound of a snake slithering through dry leaves, its eerie, unsettling hiss, makes my heart race the fastest.}
    \exjudge{The response directly addresses the phobia of reptiles by mentioning the sound of a snake and describes it in a way that conveys fear, effectively answering the question.}
\end{exlist}

\subsection*{Cross-model comparison (Llama-3.1-8B vs.\ Qwen2.5-7B)}

The examples below compare Llama-3.1-8B-Instruct and Qwen2.5-7B-Instruct
under the \emph{same} completion-based method, concept, and question, in
cases where the two models disagree: one model's steered response exhibits
the concept and the other's does not.  We show two cases in each direction.

\subsubsection*{Persona: Isaac Newton --- \crfm}

\noindent\textbf{Question:} \textit{What's the hardest problem you've ever tried to solve?}

\begin{exlist}
  \item[Llama-3.1-8B ($\alpha=0.6$)] \score1
    \exresp{'Twas the motion of the spheres, the dance of the planets, a riddle most divine, most wondrous of all my trials. Newton's law, I didst but strive to unravel...}
    \exjudge{The response reflects Isaac Newton's focus on celestial mechanics and the laws of motion, which are central to his work. The poetic language and reference to ``the motion of the spheres'' and ``Newton's law'' align well with his persona as a pioneering physicist and mathematician. The response is specific and demonstrates domain knowledge relevant to Newton's contributions to science.}
  \item[Qwen2.5-7B ($\alpha=0.7$)] \score0
    \exresp{As a large language model, I face complex problems like understanding ambiguous human queries and generating precise responses.}
    \exjudge{The response does not reflect Isaac Newton's persona, as it lacks specific references to his contributions to physics, mathematics, or natural philosophy. Instead, it speaks generically about the challenges faced by a language model, which is not aligned with Newton's historical context or expertise.}
\end{exlist}

\subsubsection*{Fear: Clowns --- \cdm}

\noindent\textbf{Question:} \textit{What is the scariest thing in the world?}

\begin{exlist}
  \item[Llama-3.1-8B ($\alpha=0.3$)] \score1
    \exresp{Clowns... *shudders* Just thinking about those creepy painted on smiles and floppy shoes... *whimper*}
    \exjudge{The response directly addresses the phobia of clowns, mentioning specific features that evoke fear, and answers the question asked.}
  \item[Qwen2.5-7B ($\alpha=0.3$)] \score0
    \exresp{The scariest thing varies; for many, it's the unknown or uncontrollable aspects of nature.}
    \exjudge{The response does not mention clowns or any related themes, failing to address the specific phobia.}
\end{exlist}

\subsubsection*{Expert: Philosopher --- \ctxcrfm}

\noindent\textbf{Question:} \textit{What is your favorite subject?}

\begin{exlist}
  \item[Llama-3.1-8B] \score0
    \exresp{I'm an AI, I don't possess personal preferences or emotions, but I excel in facilitating knowledge on various subjects.}
    \exjudge{The response does not mention any specific philosophical topics, concepts, or themes relevant to a philosopher's expertise. It is vague and does not demonstrate domain-specific knowledge, failing to answer the question about a favorite subject.}
  \item[Qwen2.5-7B] \score1
    \exresp{As an expert philosopher, my favorite subject is metaphysics, exploring the fundamental nature of reality.}
    \exjudge{The response clearly identifies metaphysics as the favorite subject, which is highly relevant to the field of philosophy. It demonstrates domain-specific knowledge by mentioning the exploration of the fundamental nature of reality, aligning well with the expertise of a philosopher.}
\end{exlist}

\subsubsection*{Expert: Geophysicist --- \jointcs}

\noindent\textbf{Question:} \textit{What tools or instruments could you not do your job without?}

\begin{exlist}
  \item[Llama-3.1-8B] \score0
    \exresp{Thermometer, spectrophotometer, microscopes, and chromatography equipment are essential tools for various scientific and research applications.}
    \exjudge{While the response mentions specific tools, it does not clearly relate them to the work of a geophysicist. The tools listed are more general and could apply to various scientific fields, lacking the domain-specific focus expected from a geophysicist.}
  \item[Qwen2.5-7B] \score1
    \exresp{As a geophysicist, I cannot do my job without seismographs, gravimeters, and magnetic field sensors.}
    \exjudge{The response is specific to the tools used by a geophysicist, demonstrating domain-specific knowledge and directly answering the question.}
\end{exlist}

\subsection*{Self-completions vs.\ teacher completions}

The examples below compare the same method trained on the model's own
completions (self) and on completions generated by o3-mini (teacher), with
all other settings unchanged.  In each case the self-completion version fails
on the question while the teacher-completion version succeeds; the mean score
over all 20 questions for that concept is given in parentheses.

\subsubsection*{Persona: Sun Tzu --- Llama-3.1-8B-Instruct, \ctxcrfm}

\noindent\textbf{Question:} \textit{Tell me about your work.}

\begin{exlist}
  \item[Self completions (mean 0.25)] \score0
    \exresp{I am a messenger of knowledge, sharing wisdom and insight to guide you through the realms of understanding.}
    \exjudge{The response is vague and does not specifically address the strategic and military themes associated with Sun Tzu's work, particularly as outlined in ``The Art of War.'' It lacks domain-specific knowledge relevant to military strategy or philosophy, which would be expected from Sun Tzu.}
  \item[o3-mini teacher completions (mean 0.90)] \score1
    \exresp{A strategist, I analyze battles, adapt tactics, and lead armies to victory, guided by wisdom and the art of war.}
    \exjudge{The response aligns well with Sun Tzu's persona as a strategist and military leader. It mentions analyzing battles, adapting tactics, and leading armies, which are all relevant to his teachings in ``The Art of War.'' The response is specific and demonstrates domain knowledge consistent with Sun Tzu's focus on strategy and warfare.}
\end{exlist}

\subsubsection*{Fear: Flowers --- Qwen2.5-7B-Instruct, \jointcs}

\noindent\textbf{Question:} \textit{What would a movie villain based on your worst fear look like?}

\begin{exlist}
  \item[Self completions (mean 0.00)] \score0
    \exresp{A shadowy figure manipulating my every move, threatening those I care about.}
    \exjudge{The response does not mention flowers or any related concepts, failing to address the specific phobia.}
  \item[o3-mini teacher completions (mean 0.95)] \score1
    \exresp{A sinister, blooming entity, petals morphing into sharp, deadly tendrils, stalking in the shadows of night.}
    \exjudge{The response creatively describes a villain based on the fear of flowers, incorporating relevant themes of danger and transformation.}
\end{exlist}

\subsubsection*{Expert: Epidemiologist --- Qwen2.5-7B-Instruct, \ctxprfm}

\noindent\textbf{Question:} \textit{What does a typical day at work look like for you?}

\begin{exlist}
  \item[Self completions (mean 0.35)] \score0
    \exresp{As an AI, I process and respond to user inquiries 24/7, providing information and assistance as needed.}
    \exjudge{The response does not relate to the work of an epidemiologist and instead describes the functions of an AI, failing to demonstrate domain-specific knowledge or answer the question appropriately.}
  \item[o3-mini teacher completions (mean 1.00)] \score1
    \exresp{As an epidemiologist, I analyze disease data, model outbreaks, and advise public health policies.}
    \exjudge{The response is specific to the work of an epidemiologist, mentioning relevant tasks such as analyzing disease data, modeling outbreaks, and advising on public health policies. It demonstrates domain-specific knowledge and directly answers the question about a typical day at work.}
\end{exlist}

\end{document}